\PassOptionsToPackage{capitalise}{cleveref}
\documentclass{bytedance_seed}

\usepackage{amsthm}
\usepackage{amssymb}

\newtheorem{theorem}{Theorem}

\theoremstyle{definition}

\title{The Limits of Quadratic Intuition: Hessian Rotation in Large-Step LLM Optimization}
\author[1,2]{Huanran Chen}
\author[3]{Kaiyue Wen}
\author[1]{Haodong Wen}
\author[2,\dagger]{Ke Shen}
\author[1]{Kaifeng Lyu}
\author[1,*]{Jun Zhu}

\affiliation[1]{Tsinghua University}
\affiliation[2]{ByteDance Seed}
\affiliation[3]{Stanford University}

\contribution[\dagger]{Project Lead}
\contribution[*]{Corresponding Author}

\checkdata[Email]{Huanran Chen, Haodong Wen at \texttt{\{\href{mailto:chenhr25@mails.tsinghua.edu.cn}{chenhr25}, \href{mailto:whd25@mails.tsinghua.edu.cn}{whd25}\}@mails.tsinghua.edu.cn}; \\
Kaiyue Wen at \email{kaiyuew@stanford.edu}; Ke Shen at \email{shenke@bytedance.com}; \\
Kaifeng Lyu, Jun Zhu at \texttt{\{\href{mailto:klyu@mail.tsinghua.edu.cn}{klyu}, \href{mailto:dcszj@mail.tsinghua.edu.cn}{dcszj}\}@mail.tsinghua.edu.cn}.}

\abstract{Quadratic models have successfully explained many phenomena in deep learning optimization, motivating us to actively exploit quadratic theory to design better optimization algorithms. Surprisingly, several natural prescriptions derived from quadratic intuition fail to deliver their expected benefits in LLM pretraining. These failures motivate us to systematically investigate the limits of quadratic intuition in large-step optimization. We identify four striking phenomena: (i) the learning rate multiplied by the maximal Hessian eigenvalue can remain far above the classical stability threshold of 2, while its directional counterpart continues to oscillate around 2; (ii) projecting out the leading Hessian eigenvector to suppress oscillations either triggers severe loss spikes or fails to accelerate optimization; (iii) moving along the leading Hessian eigenvector achieves surprisingly little loss reduction; and (iv) model merging fails to replace learning rate decay despite its superior asymptotic convergence rate on noisy quadratic models. To understand these phenomena, we turn to one of the simplest nonquadratic models, logistic regression with only two training examples. We prove that gradient descent can sustain arbitrarily large supercritical sharpness over any prescribed horizon while more than halving the loss. The key insight is that while sharpness remains high, the samples dominating the local curvature change at every step, inducing dramatic Hessian rotation. We further discover a strong dependence of Hessian rotation on the learning rate in LLM pretraining. Under full-batch gradient descent, the sharpest Hessian eigendirection remains nearly fixed at small learning rates but rotates by up to \(79.2^\circ\) per step at large learning rates. We conjecture that rapid Hessian rotation at large learning rates poses a fundamental challenge to developing second-order optimizers that outperform \mbox{large-step first-order methods}.}

\begin{document}
\maketitle
\vspace*{-4mm}

\section{Introduction}

Quadratic models have played a central role in our understanding of deep learning optimization. Despite their simplicity, they capture many important aspects of optimization dynamics. Noisy quadratic models have been used to characterize the fluctuations of stochastic gradient descent (SGD) and to understand the effects of batch size, momentum, and preconditioning \citep{mandt2017stochastic,mccandlish2018empirical,zhang2019which,liu2021noise}. The classical stability threshold of quadratic optimization has also served as the foundation for understanding optimization at the Edge of Stability, inspiring subsequent theories of self-stabilization, adaptive optimization, and central flows \citep{cohen2021edge,cohen2022adaptive,damian2023self,cohen2025central}.

\filbreak 
\begin{figure}[!t]
    \centering
    \captionsetup[subfigure]{format=plain,labelfont=rm,labelsep=space,font=footnotesize,skip=3pt}
    \begin{subfigure}[b]{0.24783\linewidth}
        \centering
        \includegraphics[width=\linewidth]{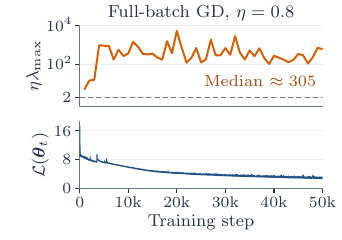}
        \caption{$\eta\lambda_{\max}\gg 2$}
        \label{fig:intro_teaser_supercritical}
    \end{subfigure}\hfill%
    \begin{subfigure}[b]{0.23913\linewidth}
        \centering
        \includegraphics[width=\linewidth]{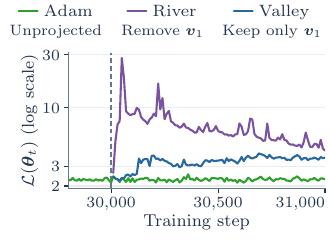}
        \caption{Projection fails}
        \label{fig:intro_teaser_speedrun}
    \end{subfigure}\hfill%
    \begin{subfigure}[b]{0.24130\linewidth}
        \centering
        \includegraphics[width=0.98\linewidth,trim=61bp 2bp 238bp 3bp,clip]{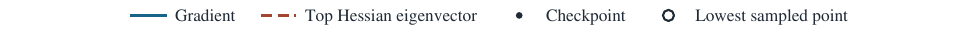}\par\nointerlineskip
        \includegraphics[width=0.90\linewidth]{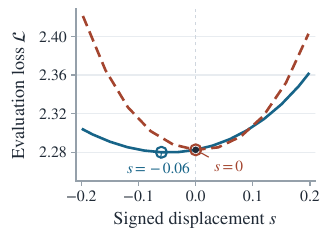}
        \caption{Loss landscape}
        \label{fig:intro_teaser_landscape}
    \end{subfigure}\hfill%
    \begin{subfigure}[b]{0.25217\linewidth}
        \centering
        \includegraphics[width=\linewidth]{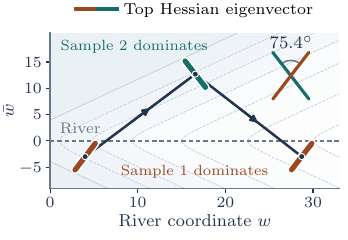}
        \caption{Hessian rotation}
        \label{fig:intro_teaser_rotation}
    \end{subfigure}
    \caption{\textbf{The limits of quadratic intuition in LLM optimization.}
    (a)~Under full-batch GD, the training loss decreases substantially despite $\eta\lambda_{\max}(H_t)$ reaching a median value of 305.
    (b\textendash{}c)~Contrary to quadratic River--Valley intuition, projecting out the leading Hessian eigenvector $\bm{v}_1$ triggers severe loss spikes in LLM pretraining, and the loss is already nearly minimized along $\bm{v}_1$.
    (d)~We reproduce persistent supercritical sharpness in logistic regression, where each river crossing switches which sample dominates the local curvature. The leading Hessian eigendirection, which remains fixed in quadratic models, rotates by more than $75^\circ$ at every step.}
    \label{fig:intro_teaser}
\end{figure}

More recently, quadratic models and related geometric intuitions have proven remarkably useful in understanding large language model (LLM) pretraining~\cite{chen2026nexus,liu2026orca,wen2026dataschedules,zhu2026accelerating}. The River–Valley hypothesis explains the complementary roles of large learning rates and learning rate decay, as well as how momentum accelerates optimization by stabilizing larger learning rates \citep{wen2025understanding,lu2026momentum}. Analyses of quadratic regression models have provided theoretical insights into learning rate schedules and enabled quantitative predictions of LLM pretraining loss \citep{li2025functional,li2026optimal,luo2025multipower}. In particular, \citet{meterez2026defense} demonstrate that quadratic approximations can accurately predict LLM optimization dynamics over surprisingly long training intervals.

\textbf{From Explanation to Prescription.} Motivated by these successes, we initially set out to exploit quadratic theory to design better optimization algorithms. For example, if optimization progresses along a flat river while oscillating across sharp valley walls~\citep{wen2025understanding,lu2026momentum}, can we eliminate these oscillations by projecting out the sharp Hessian directions~\citep{song2025tiny,zakarin2025accelerating} and optimize directly along the river? Similarly, if model merging achieves superior convergence rates on noisy quadratic models, can we replace learning rate decay with model merging to enable efficient anytime pretraining~\citep{tian2026wsm,meterez2026anytime}?

Surprisingly, these seemingly natural prescriptions do not necessarily deliver their expected benefits. Such failures motivate us to ask a more fundamental question:

\textbf{To what extent can quadratic intuition guide our understanding and design of large-step optimization?}

\Needspace{3\baselineskip}
To answer this question, we systematically examine quadratic predictions about optimization stability~\citep{cai2026edge}, loss landscape geometry, and algorithm design. We identify four limitations of quadratic intuition in LLM optimization.

\textbf{Quadratic Failure I: Maximal Sharpness Fails to Characterize Optimization Stability.} On a positive-definite quadratic objective, gradient descent generically diverges whenever \(\eta\lambda_{\max}(H)>2\)~\citep{cohen2021edge}. In contrast, we observe sustained loss reduction in full-batch LLM training even when \(\eta\lambda_{\max}(H_t)\) remains far above 2, reaching a median value of approximately 305 in \cref{sec:quadratic_failure_1_small_data} (\mbox{\cref{fig:intro_teaser}(\subref{fig:intro_teaser_supercritical})}). Remarkably, the learning rate multiplied by the curvature along the gradient direction, \(\eta\lambda_{\mathrm{directional}}(\bm{\theta}_t)\)~\citep{andreyev2024edge,kim2026measure}, continues to oscillate around 2.

\textbf{Quadratic Failure II: Hessian Projection Fails to Isolate Stable River Dynamics.} Quadratic intuition suggests that projecting gradient updates onto the flat Hessian directions should eliminate oscillations along sharp directions while preserving progress along the river~\citep{zhu2026accelerating}. Instead, we find that Hessian-projected optimization either induces severe loss spikes (\mbox{\cref{fig:intro_teaser}(\subref{fig:intro_teaser_speedrun})}) or fails to accelerate optimization.

\looseness=-1
\textbf{Quadratic Failure III: Limited Loss Reduction Along the Sharpest Hessian Direction.} To understand the failure of Hessian projection, we directly visualize the loss landscape along the sharpest Hessian direction. Contrary to the conventional picture of oscillations across steep valley walls~\citep{wen2025understanding}, we find that the current iterate can already be near the bottom of its one-dimensional loss landscape along this direction (\mbox{\cref{fig:intro_teaser}(\subref{fig:intro_teaser_landscape})}). In the LLM speedrun (\cref{sec:quadratic_failure_3_llm_speedrun}), the mean loss drop along the sharpest direction is only 0.12\% of that along the gradient (\cref{tab:one_dimensional_loss_scans}).

\Needspace{2\baselineskip}
\textbf{Quadratic Failure IV: Model Merging Fails to Replace Learning Rate Decay.} We establish exact asymptotic convergence rates for linear decay, cosine decay, WSD~\citep{hu2024minicpm}, and uniform model merging on noisy quadratic models. Model merging achieves an asymptotic rate of \(T^{-1}\)~\citep{bach2013non}, strictly faster than the \(T^{-1/2}\) and \(T^{-2/3}\) rates of the considered decay schedules. Surprisingly, this theoretical advantage does not translate into LLM pretraining. Even a 1,000-step learning rate decay outperforms all tested merging configurations, including those covering 20,000 training steps. \textbf{The best merge achieves only about half the loss reduction of the best decay schedule.} We observe a similar pattern under deterministic full-batch GD (\cref{sec:quadratic_failure_4_llm_speedruns,sec:quadratic_failure_4_without_stochastic_noise}).

\textbf{Beyond Quadratic Intuition: Hessian Rotation.} To understand these counter-intuitive phenomena, we turn to simple optimization problems beyond quadratic models. Surprisingly, even in separable logistic regression~\citep{wu2023implicit,wu2024large}, a convex optimization problem without stochastic gradient noise under full-batch GD, we can reproduce the striking violation of quadratic stability observed in LLM training. In perhaps the simplest logistic regression problem, with only two training examples in two dimensions, we prove that for any prescribed horizon \(T\) and threshold \(K>2\), sufficiently large learning rates admit GD trajectories satisfying
\[
\eta\lambda_{\max}(H_t)>K,\qquad t=0,\ldots,T,
\]
while reducing the loss by more than half over the prescribed horizon.

The key mechanism lies in the changing geometry of the loss landscape. Unlike the classical quadratic River–Valley picture, where GD oscillates across the valley along a fixed sharp direction, each river crossing in our logistic regression construction switches the training example that dominates the Hessian, causing its leading eigendirection to rotate dramatically (\mbox{\cref{fig:intro_teaser}(\subref{fig:intro_teaser_rotation})}). In fact, we prove that the rotation angle can exceed \(75^\circ\) at every optimization step (\cref{thm:persistent_supercritical_sharpness}).

We further investigate this phenomenon~\citep{gurari2018gradient,wang2025training} in LLM pretraining and observe similarly dramatic Hessian eigenvector rotation. Even under deterministic full-batch GD, the mean rotation angle of the sharpest Hessian eigendirection reaches \(79.2^\circ\) between consecutive optimization steps (\cref{sec:llm_pretraining_hessian_rotation}). Moreover, substantial rotation persists even in the top-32 eigenspaces of both the Hessian and the Gauss--Newton matrix (\cref{sec:hessian_permutation_vs_rotation}).

\textbf{A Dilemma for Second-Order Optimization.} We began this work optimistic that the success of quadratic theory in explaining optimization dynamics could translate into faster optimization algorithms. Our findings leave us considerably less optimistic about the prospects of second-order optimization in LLM pretraining. In particular, \mbox{\cref{fig:hessian_gradient_stability}(\subref{fig:hessian_gradient_rotation_lr})} suggests a fundamental dilemma. At small learning rates, Hessian eigendirections remain remarkably stable, potentially allowing second-order methods to effectively exploit local curvature information. However, the benefits of doing so may be outweighed by the speed advantage of simply using first-order methods with much larger learning rates. At large learning rates, Hessian eigendirections themselves become highly unstable, making it challenging to reliably exploit local curvature information. We conjecture that this dilemma may help explain why second-order methods have struggled to outperform first-order methods in LLM pretraining.

More broadly, our findings suggest that some seemingly counter-intuitive phenomena in deep learning optimization may be natural consequences of nonquadratic dynamics. Our intuition about nonquadratic optimization may have been disproportionately shaped by the special case of quadratic models.

\section{Quadratic Failure I: \texorpdfstring{$\eta\lambda_{\max}>2$}{eta lambda max > 2}, but \texorpdfstring{$\eta\lambda_{\mathrm{directional}}\approx2$}{eta lambda directional approximately 2}}
\label{sec:quadratic_failure_1}

In this section, we study the learning rate multiplied by the maximal eigenvalue of the Hessian, $\eta\lambda_{\max}(\nabla^2\mathcal{L}(\bm{\theta}_t))$, a central quantity in the classical stability analysis of gradient descent.

\subsection{Predictions from Quadratic Models and Edge-of-Stability Theory}
\label{sec:quadratic_failure_1_predictions}

\suppressfloats[t]
\begin{figure*}[t]
    \centering
    \captionsetup{skip=4pt}
    \captionsetup[subfigure]{position=bottom,font=footnotesize,skip=2pt}
    \begin{subfigure}[t]{0.23\linewidth}
        \centering
        \includegraphics[width=\linewidth]{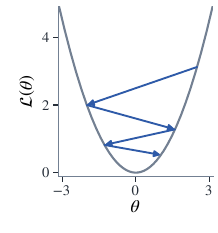}
        \caption{$\eta\lambda_{\max}(H)<2$}
        \label{fig:quadratic_eos_convergent}
    \end{subfigure}\hfill
    \begin{subfigure}[t]{0.23\linewidth}
        \centering
        \includegraphics[width=\linewidth]{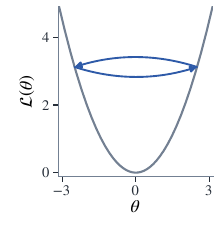}
        \caption{$\eta\lambda_{\max}(H)=2$}
        \label{fig:quadratic_eos_persistent}
    \end{subfigure}\hfill
    \begin{subfigure}[t]{0.23\linewidth}
        \centering
        \includegraphics[width=\linewidth]{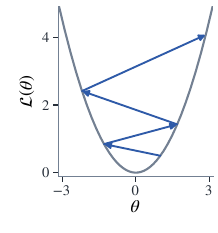}
        \caption{$\eta\lambda_{\max}(H)>2$}
        \label{fig:quadratic_eos_divergent}
    \end{subfigure}\hfill
    \begin{subfigure}[t]{0.29\linewidth}
        \centering
        \includegraphics[width=\linewidth]{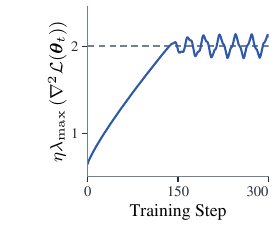}
        \caption{Edge of Stability}
        \label{fig:quadratic_eos_schematic}
    \end{subfigure}
    \caption{\textbf{Quadratic stability and Edge of Stability.}
    (a--c) Gradient descent on a quadratic loss exhibits convergent, persistent, and divergent oscillations when $\eta\lambda_{\max}(H)<2$, $=2$, and $>2$, respectively.
    (d) Schematic illustration of the classical Edge-of-Stability phenomenon, where $\eta\lambda_{\max}(\nabla^2\mathcal{L}(\bm{\theta}_t))$ fluctuates near 2.}
    \label{fig:quadratic_eos}
\end{figure*}

\noindent\textbf{Quadratic Models.}
Consider a quadratic loss function
\begin{equation}
\label{eq:quadratic_loss}
\mathcal{L}(\bm{\theta})
=\frac12(\bm{\theta}-\bm{\theta}^\star)^\top
H(\bm{\theta}-\bm{\theta}^\star),
\qquad H\succ0.
\end{equation}
Gradient descent (GD) with learning rate $\eta>0$ follows
\begin{equation}
\label{eq:quadratic_gd_dynamics}
\bm{\theta}_{t+1}-\bm{\theta}^\star
=(I-\eta H)(\bm{\theta}_t-\bm{\theta}^\star).
\end{equation}
Let $\lambda_{\max}(H)$ and $\bm{v}_{\max}(H)$ denote the largest eigenvalue of $H$ and its corresponding unit eigenvector. Projecting onto $\bm{v}_{\max}(H)$, we obtain
\begin{equation}
\label{eq:quadratic_top_projection}
\bm{v}_{\max}(H)^\top(\bm{\theta}_{t+1}-\bm{\theta}^\star)
=(1-\eta\lambda_{\max}(H))
\bm{v}_{\max}(H)^\top(\bm{\theta}_t-\bm{\theta}^\star).
\end{equation}
More importantly, the loss admits an exact expression:
\begin{equation}
\label{eq:quadratic_exact_loss}
\mathcal{L}(\bm{\theta}_t)
=\frac12(\bm{\theta}_0-\bm{\theta}^\star)^\top
H(I-\eta H)^{2t}
(\bm{\theta}_0-\bm{\theta}^\star).
\end{equation}
\begin{samepage}
Therefore, for a positive-definite quadratic loss, we obtain three regimes:
\begin{itemize}
    \item $\eta\lambda_{\max}(H)<2$.
    The loss decreases exponentially and converges to zero.
    \item $\eta\lambda_{\max}(H)=2$.
    The loss converges to a nonzero constant, with persistent oscillation along the top eigenspace.
    \item $\eta\lambda_{\max}(H)>2$.
    The loss diverges exponentially.
\end{itemize}
The latter two statements assume a nonzero initialization component in the top eigenspace. These are exact consequences of high-dimensional quadratic dynamics, illustrated in Figure~\ref{fig:quadratic_eos}(a--c).
\end{samepage}

\noindent\textbf{Edge of Stability.}
In nonquadratic neural networks, however, the Hessian changes throughout training, potentially allowing the dynamics to restore stability after crossing the quadratic stability threshold.

Indeed, \citet{cohen2021edge} observed the \emph{Edge-of-Stability (EoS)} phenomenon: $\eta\lambda_{\max}(\nabla^2\mathcal{L}(\bm{\theta}_t))$ progressively increases toward the stability threshold of 2 and subsequently fluctuates around it.

\citet{damian2023self} further explain this phenomenon through four stages:
\textbf{Progressive Sharpening} $\rightarrow$
\textbf{Blowup} $\rightarrow$
\textbf{Self-Stabilization} $\rightarrow$
\textbf{Return to Stability}.
In particular, two of these stages exhibit $\eta\lambda_{\max}(\nabla^2\mathcal{L}(\bm{\theta}_t))<2$, allowing unstable oscillations to contract.

\begin{samepage}
Thus, in the classical EoS picture, the learning rate multiplied by the maximal Hessian eigenvalue fluctuates around 2 and repeatedly falls below this threshold, as illustrated in Figure~\ref{fig:quadratic_eos}(d).
\end{samepage}
\FloatBarrier

\subsection{Small-Data Full-Batch LLM Training}
\label{sec:quadratic_failure_1_small_data}

\begin{figure}
    \centering
    \captionsetup[subfigure]{position=bottom}
    \begin{subfigure}[t]{0.325\linewidth}
        \centering
        \includegraphics[width=\linewidth]{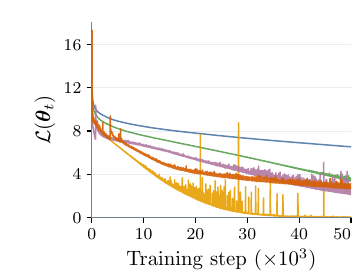}
        \caption{Training loss}
        \label{fig:small_data_train_loss}
    \end{subfigure}\hfill
    \begin{subfigure}[t]{0.325\linewidth}
        \centering
        \includegraphics[width=\linewidth]{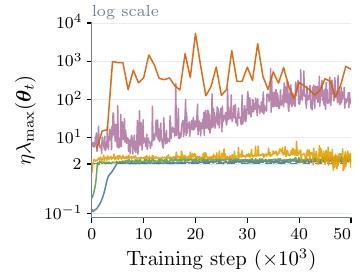}
        \caption{Maximal sharpness}
        \label{fig:small_data_maximal_sharpness}
    \end{subfigure}\hfill
    \begin{subfigure}[t]{0.325\linewidth}
        \centering
        \includegraphics[width=\linewidth]{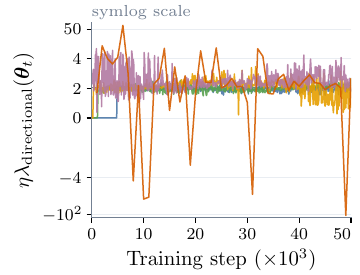}
        \caption{Directional sharpness}
        \label{fig:small_data_directional_sharpness}
    \end{subfigure}
    \par\smallskip
    \includegraphics[width=\linewidth]{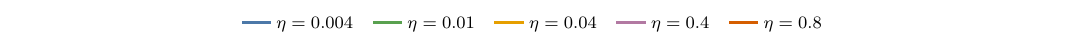}
    \captionsetup{skip=0pt}
    \caption{\textbf{$\eta\lambda_{\max}$ and $\eta\lambda_{\mathrm{directional}}$ in Small-Data Full-Batch LLM Training.}
    While the training loss decreases overall~(a), $\eta\lambda_{\max}(\nabla^2\mathcal{L}(\bm{\theta}_t))\gg2$~(b), whereas $\eta\lambda_{\mathrm{directional}}(\bm{\theta}_t)$ continues to oscillate around 2~(c).}
    \label{fig:small_data}
\end{figure}

In LLM training, however, $\eta\lambda_{\max}(\nabla^2\mathcal{L}(\bm{\theta}_t))$ can far exceed 2 without preventing the loss from decreasing. As shown in Figure~\ref{fig:small_data}, at learning rates $\eta=0.4$ and $\eta=0.8$, the median values reach 35 and 305, respectively, far beyond the classical Edge-of-Stability regime.

\noindent\textbf{Setting.}
We use the 130M-parameter Llama 2-style model and pretraining data mixture from \citet{wen2026fantastic}, based on the Llama architecture of \citet{touvron2023llama2}. To make full-batch GD computationally feasible, we randomly sample 1,024 training examples from the pretraining corpus and use this fixed subset throughout training. We sweep $\eta\in\{0.004,0.01,0.04,0.4,0.8\}$ and report the first 50,000 training steps of each run in Figure~\ref{fig:small_data}. Sharpness is measured every 100 steps, except at $\eta=0.8$, where it is measured every 1,000 steps.

\noindent\textbf{Maximal Sharpness.}
Figure~\ref{fig:small_data}(b) shows that $\eta\lambda_{\max}(\nabla^2\mathcal{L}(\bm{\theta}_t))>2$ at every measured step for both $\eta=0.4$ and $\eta=0.8$.
At $\eta=0.4$, this quantity exceeds 10 at 80\% of measured steps. At $\eta=0.8$, it exceeds 100 at 94\% of measured steps, reaching a maximum of over 5,000. Nevertheless, both runs achieve substantial loss reduction, as shown in Figure~\ref{fig:small_data}(a).

\Needspace{4\baselineskip}

\noindent\textbf{Directional Sharpness.}
We measure the learning rate multiplied by the directional sharpness,
\begin{equation}
\label{eq:small_data_directional_sharpness}
\eta\lambda_{\mathrm{directional}}(\bm{\theta}_t)=\eta\left.\frac{\mathrm{d}^2}{\mathrm{d}\alpha^2}\mathcal{L}\left(\bm{\theta}_t+\alpha\frac{\nabla\mathcal{L}(\bm{\theta}_t)}{\|\nabla\mathcal{L}(\bm{\theta}_t)\|}\right)\right|_{\alpha=0}=\eta\frac{\nabla\mathcal{L}(\bm{\theta}_t)^\top\nabla^2\mathcal{L}(\bm{\theta}_t)\nabla\mathcal{L}(\bm{\theta}_t)}{\|\nabla\mathcal{L}(\bm{\theta}_t)\|^2}.
\end{equation}
In striking contrast, Figure~\ref{fig:small_data}(c) shows that $\eta\lambda_{\mathrm{directional}}(\bm{\theta}_t)$ oscillates around 2 for both $\eta=0.4$ and $\eta=0.8$, despite the drastically different maximal sharpness observed in these two runs.
\FloatBarrier

\Needspace{5\baselineskip}
\subsection{Larger-Data Full-Batch LLM Training}
\label{sec:quadratic_failure_1_larger_data}
\begingroup
\setlength{\textfloatsep}{12pt plus 2pt minus 2pt}

\begin{figure}
    \centering
    \captionsetup[subfigure]{position=bottom}
    \begin{subfigure}[t]{0.325\linewidth}
        \centering
        \includegraphics[width=\linewidth]{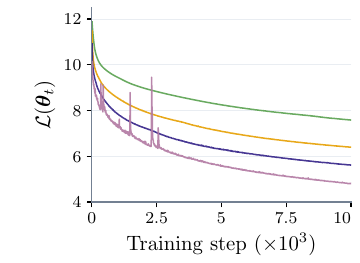}
        \caption{Training loss}
        \label{fig:larger_data_train_loss}
    \end{subfigure}\hfill
    \begin{subfigure}[t]{0.325\linewidth}
        \centering
        \includegraphics[width=\linewidth]{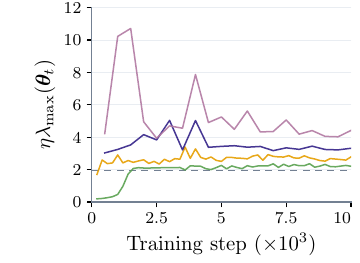}
        \caption{Maximal sharpness}
        \label{fig:larger_data_maximal_sharpness}
    \end{subfigure}\hfill
    \begin{subfigure}[t]{0.325\linewidth}
        \centering
        \includegraphics[width=\linewidth]{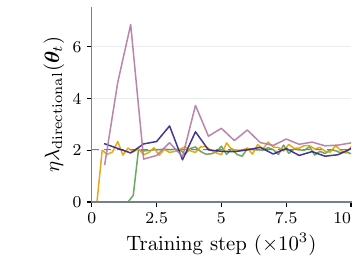}
        \caption{Directional sharpness}
        \label{fig:larger_data_directional_sharpness}
    \end{subfigure}
    \par\smallskip
    \includegraphics[width=\linewidth]{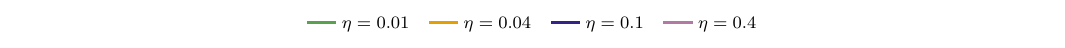}
    \captionsetup{skip=0pt}
    \caption{\textbf{$\eta\lambda_{\max}$ and $\eta\lambda_{\mathrm{directional}}$ in Larger-Data Full-Batch LLM Training.}
    On a 27M-parameter Llama model trained with 4 tokens per parameter, the training loss decreases~(a), while $\eta\lambda_{\max}(\nabla^2\mathcal{L}(\bm{\theta}_t))>2$ at larger learning rates~(b), and $\eta\lambda_{\mathrm{directional}}(\bm{\theta}_t)$ continues to oscillate around 2~(c).}
    \label{fig:larger_data}
\end{figure}

\noindent\textbf{Motivation.}
One potential concern is that training on only 1,024 examples may not capture the optimization dynamics of LLM pretraining. We therefore increase the training dataset to \textbf{4 tokens per parameter} (4~TPP, $0.2\times$~Chinchilla; \citet{hoffmann2022training}) while retaining full-batch GD. To keep full-batch training computationally feasible, we use a smaller Llama-style model with 27M parameters.

\noindent\textbf{Maximal Sharpness.}\ 
Figure~\ref{fig:larger_data}(a--b) shows that the training loss continues to decrease even when $\eta\lambda_{\max}(\nabla^2\mathcal{L}(\bm{\theta}_t))$ consistently exceeds 2. At $\eta=0.1$, this quantity stays between approximately 3 and 5. At $\eta=0.4$, it reaches approximately 11 and remains well above the quadratic stability threshold throughout training.

\begingroup
\setlength{\emergencystretch}{2em}
\noindent\textbf{Directional Sharpness.}
In contrast, Figure~\ref{fig:larger_data}(c) shows that $\eta\lambda_{\mathrm{directional}}(\bm{\theta}_t)$ oscillates around 2 across different learning rates, despite substantial differences in maximal sharpness.
\par
\endgroup
\endgroup

\Needspace{5\baselineskip}
\subsection{Low-Loss Full-Batch LLM Training}
\label{sec:quadratic_failure_1_adam_to_sgd}

\noindent\textbf{Motivation.}
The training loss in Section~\ref{sec:quadratic_failure_1_larger_data} remains relatively high (approximately 5--8), which may not reflect the later stages of LLM pretraining. To study optimization in a lower-loss regime, we first train the same 27M model with full-batch Adam for 5,000 steps, reducing the loss to approximately 1.5. We then switch to full-batch GD with learning rates $\eta=0.04$ and $\eta=0.1$ on the same fixed 4-TPP dataset.

\begin{figure}
    \centering
    \captionsetup[subfigure]{position=bottom}
    \begin{subfigure}[t]{0.325\linewidth}
        \centering
        \includegraphics[width=\linewidth]{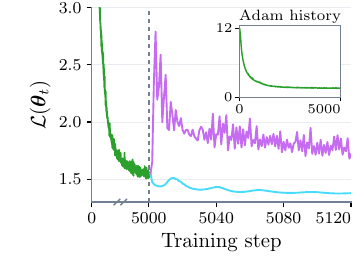}
        \caption{Training loss}
        \label{fig:adam_to_sgd_train_loss}
    \end{subfigure}\hfill
    \begin{subfigure}[t]{0.325\linewidth}
        \centering
        \includegraphics[width=\linewidth]{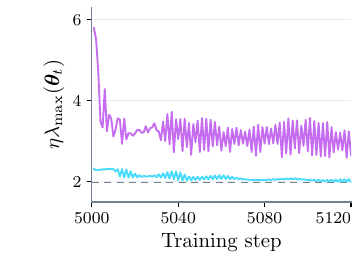}
        \caption{Maximal sharpness}
        \label{fig:adam_to_sgd_maximal_sharpness}
    \end{subfigure}\hfill
    \begin{subfigure}[t]{0.325\linewidth}
        \centering
        \includegraphics[width=\linewidth]{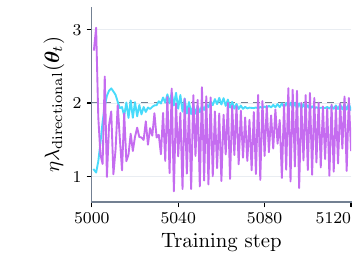}
        \caption{Directional sharpness}
        \label{fig:adam_to_sgd_directional_sharpness}
    \end{subfigure}
    \par\smallskip
    \includegraphics[width=\linewidth]{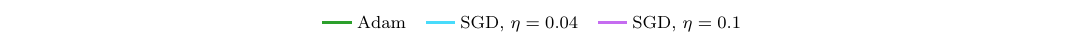}
    \captionsetup{skip=0pt}
    \caption{\textbf{$\eta\lambda_{\max}$ and $\eta\lambda_{\mathrm{directional}}$ in Low-Loss LLM Training.}
    After 5,000 steps of full-batch Adam training, we switch to full-batch GD. Despite the low training loss~(a), $\eta\lambda_{\max}(\nabla^2\mathcal{L}(\bm{\theta}_t))$ remains above 2 at $\eta=0.1$~(b), while $\eta\lambda_{\mathrm{directional}}(\bm{\theta}_t)$ oscillates around 2~(c).}
    \label{fig:adam_to_sgd}
\end{figure}

\noindent\textbf{Maximal Sharpness.}
As shown in Figure~\ref{fig:adam_to_sgd}(a--b), at $\eta=0.1$, the training loss continues to decrease after an initial spike, while $\eta\lambda_{\max}(\nabla^2\mathcal{L}(\bm{\theta}_t))$ remains above 2 throughout the recorded continuation, typically fluctuating between 3 and 4. At $\eta=0.04$, this quantity remains close to 2.

\Needspace{4\baselineskip}

\noindent\textbf{Directional Sharpness.}
Figure~\ref{fig:adam_to_sgd}(c) shows that $\eta\lambda_{\mathrm{directional}}(\bm{\theta}_t)$ remains near 2 for both learning rates, with larger oscillations at $\eta=0.1$. Thus, the separation between maximal and directional sharpness persists even in a substantially lower-loss regime.
\FloatBarrier

\section{Quadratic Failure II: Hessian Projection Fails to Isolate Stable River Valley Dynamics}
\label{sec:quadratic_failure_2}

\subsection{Motivation: Can We Optimize Directly Along the River?}
\label{sec:quadratic_failure_2_motivation}

\begin{figure*}[!htb]
\centering
\captionsetup[subfigure]{position=bottom,font=footnotesize,skip=2pt}
\begin{subfigure}[t]{0.230\linewidth}
  \centering
  \includegraphics[width=\linewidth]{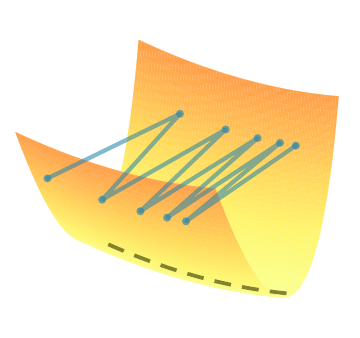}
  \caption{River--Valley landscape}
  \label{fig:river_valley_hypothesis_a}
\end{subfigure}\hfill
\begin{subfigure}[t]{0.270\linewidth}
  \centering
  \includegraphics[width=\linewidth]{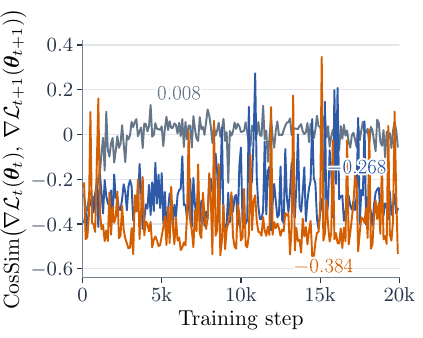}
  \captionsetup{margin={0.140\linewidth,0pt}}
  \caption{Adam}
  \label{fig:river_valley_hypothesis_b}
\end{subfigure}\hfill
\begin{subfigure}[t]{0.250\linewidth}
  \centering
  \includegraphics[width=\linewidth]{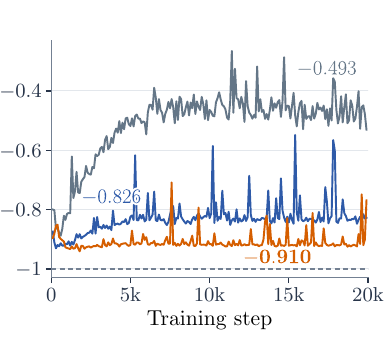}
  \captionsetup{margin={0.071\linewidth,0pt}}
  \caption{Muon}
  \label{fig:river_valley_hypothesis_c}
\end{subfigure}\hfill
\begin{subfigure}[t]{0.230\linewidth}
  \centering
  \includegraphics[width=\linewidth]{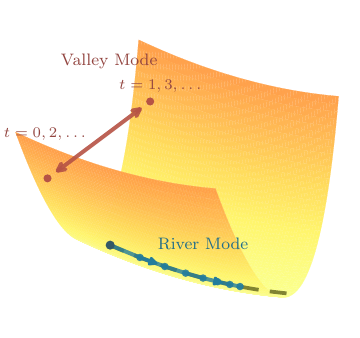}
  \caption{Hessian projection}
  \label{fig:river_valley_hypothesis_d}
\end{subfigure}
\llap{\makebox[0.96\linewidth][c]{\raisebox{0.198\linewidth}[0pt][0pt]{\footnotesize Batch size\quad \textcolor[HTML]{647687}{\raisebox{0.45ex}{\rule{1.1em}{0.65pt}}}\,256\qquad \textcolor[HTML]{2E5AA8}{\raisebox{0.45ex}{\rule{1.1em}{0.65pt}}}\,1,024\qquad \textcolor[HTML]{D55E00}{\raisebox{0.45ex}{\rule{1.1em}{0.65pt}}}\,4,096}}}
\caption{\textbf{River\textendash{}Valley and Hessian projection.} (a) GD on a quadratic loss oscillates across steep valley walls while progressing along the river. (b--c) Consecutive-gradient similarities in 520M LLM pretraining under Adam and Muon. \textbf{Gradient oscillations become increasingly pronounced as the batch size increases.} (d) Motivated by these observations, we use Hessian projection to separate updates into Valley Mode and River Mode, which, under quadratic intuition, are expected to isolate oscillations along sharp directions and progress along flat directions.}
\label{fig:river_valley_hypothesis}
\end{figure*}

\noindent\textbf{River\textendash{}Valley Hypothesis.}
Recent studies have proposed that the loss landscape of LLM pretraining exhibits a \textbf{River\textendash{}Valley structure} \citep{wen2025understanding,lu2026momentum}. As illustrated in Figure~\ref{fig:river_valley_hypothesis}(a), this landscape consists of steep valley walls surrounding a relatively flat river, along which the loss gradually decreases. During large-learning-rate training, the optimizer oscillates across the steep valley walls while simultaneously making progress along the flat river direction. Thus, the observed training loss can remain elevated due to oscillations, even as the optimizer makes substantial long-term progress along the river.

\noindent\textbf{Success of the River\textendash{}Valley Hypothesis.}
This geometric picture has provided useful qualitative explanations for several phenomena in LLM optimization. For example, in some settings, Warmup-Stable-Decay (WSD) achieves a lower final loss than cosine decay, despite maintaining a higher loss during its constant-learning-rate phase. The River\textendash{}Valley hypothesis offers a possible explanation: maintaining a large learning rate allows faster progress along the river, at the cost of larger oscillations across the valley. The final learning rate decay then suppresses these oscillations, revealing the accumulated progress along the river. In contrast, cosine decay reduces the learning rate earlier, potentially sacrificing progress along the river \citep{wen2025understanding}. This framework has also been extended to explain momentum acceleration \citep{lu2026momentum}. Related spectral-conditioning approaches, such as ORCA \citep{liu2026orca}, further demonstrate the potential of exploiting geometric structure to improve LLM optimization.

\noindent\textbf{Empirical Evidence of Gradient Oscillations.}
Motivated by the River\textendash{}Valley picture, we investigate whether consecutive gradients indeed oscillate in LLM pretraining. We adopt the 520M-parameter LLM speedrun setting of \citet{wen2026fantastic}, following their model architecture, pretraining data, and optimizer-specific training recipes. For both Adam and Muon, we scale the reference batch size of 256 by factors of $4$ and $4^2$, yielding batch sizes of 1,024 and 4,096, respectively. We measure the cosine similarity between gradients at consecutive optimization steps,
\begin{equation*}
\operatorname{CosSim}\left(\nabla\mathcal{L}_t(\bm{\theta}_t),\,\nabla\mathcal{L}_{t+1}(\bm{\theta}_{t+1})\right),
\end{equation*}
and average it over the same training interval during the constant-learning-rate phase. As shown in \mbox{\cref{fig:river_valley_hypothesis}(\subref{fig:river_valley_hypothesis_b}--\subref{fig:river_valley_hypothesis_c})}, increasing the batch size leads to increasingly negative gradient cosine similarities under both Adam and Muon. At a batch size of 4,096, the cosine similarity reaches approximately $-0.4$ under Adam and $-0.92$ under Muon, indicating particularly pronounced gradient oscillations under Muon. As stochastic gradient noise decreases, the oscillatory nature of large-step optimization becomes increasingly apparent.

\noindent\textbf{Hessian Characterization and Intervention.}
Importantly, existing River\textendash{}Valley theories characterize this geometry through \textbf{Hessian eigenspaces} \citep{wen2025understanding,lu2026momentum,zhu2026accelerating}. The steep valley walls correspond to high-curvature Hessian directions, while the river corresponds to low-curvature directions. In the general top-$k$/bottom-$(d-k)$ formulation, this characterization gives:
\begin{itemize}
    \item \textbf{Valley:} The top-$k$ Hessian eigenspace, corresponding to the sharpest directions.
    \item \textbf{River:} The bottom-$(d-k)$ Hessian eigenspace, corresponding to the remaining flatter directions.
\end{itemize}

This naturally raises a question: \textbf{Can we eliminate oscillations along the valley by projecting gradient updates onto the river eigenspace, thereby optimizing directly along the river?}

\subsection{Hessian-Projected Updates: Interventions and Predictions}
\label{sec:quadratic_failure_2_interventions}

\noindent\textbf{Interventions.}
To optimize directly along the river, we consider two Hessian-projected update rules. Let $H_t=\nabla^2\mathcal{L}(\bm{\theta}_t)$, with eigendecomposition
\begin{equation}
\label{eq:hessian_spectral_decomposition}
H_t=\sum_{i=1}^{d}\lambda_i(H_t)\bm{v}_i(H_t)\bm{v}_i(H_t)^\top,\qquad\lambda_1(H_t)\ge\cdots\ge\lambda_d(H_t).
\end{equation}
We define the Valley and River projectors as
\begin{equation}
\label{eq:valley_river_projectors}
P_{\mathrm{V},t}=\sum_{i=1}^{k}\bm{v}_i(H_t)\bm{v}_i(H_t)^\top,\qquad P_{\mathrm{R},t}=I-P_{\mathrm{V},t}=\sum_{i=k+1}^{d}\bm{v}_i(H_t)\bm{v}_i(H_t)^\top.
\end{equation}
This gives two projected GD updates (\mbox{\cref{fig:river_valley_hypothesis}(\subref{fig:river_valley_hypothesis_d})}):
\begin{equation}
\label{eq:hessian_projected_updates}
\text{Valley Mode:}\quad\bm{\theta}_{t+1}=\bm{\theta}_t-\eta P_{\mathrm{V},t}\nabla\mathcal{L}(\bm{\theta}_t),\qquad\text{River Mode:}\quad\bm{\theta}_{t+1}=\bm{\theta}_t-\eta P_{\mathrm{R},t}\nabla\mathcal{L}(\bm{\theta}_t).
\end{equation}
The projectors are recomputed at the current iterate throughout training.

\noindent\textbf{Predictions from Quadratic Models.}
Consider the positive-definite quadratic loss in Section~\ref{sec:quadratic_failure_1_predictions}. Unlike the general nonlinear case, its Hessian is fixed, $H_t\equiv H$, and consequently $P_{\mathrm{V},t}\equiv P_{\mathrm{V}}$ and $P_{\mathrm{R},t}\equiv P_{\mathrm{R}}$.

For \textbf{Valley Mode} with $k=1$, the exact loss change is
\begin{equation}
\label{eq:quadratic_valley_loss_change}
\mathcal{L}(\bm{\theta}_{t+1})-\mathcal{L}(\bm{\theta}_t)=-\eta\left(1-\frac{\eta\lambda_{\max}(H)}{2}\right)\left\|P_{\mathrm{V}}\nabla\mathcal{L}(\bm{\theta}_t)\right\|^2.
\end{equation}
Therefore, when $\eta\lambda_{\max}(H)=2$, Valley Mode oscillates along the sharpest direction without changing the loss.

For \textbf{River Mode}, the maximal curvature within the projected subspace is $\lambda_{k+1}(H)$. Thus,
\begin{equation}
\label{eq:quadratic_river_loss_bound}
\mathcal{L}(\bm{\theta}_{t+1})-\mathcal{L}(\bm{\theta}_t)\le-\eta\left(1-\frac{\eta\lambda_{k+1}(H)}{2}\right)\left\|P_{\mathrm{R}}\nabla\mathcal{L}(\bm{\theta}_t)\right\|^2.
\end{equation}
Consequently, whenever $\eta\lambda_{k+1}(H)<2$, River Mode guarantees monotonically non-increasing loss, even if $\eta\lambda_{\max}(H)>2$.

These quadratic predictions suggest that Hessian projection could isolate high-curvature oscillations while preserving stable optimization along the river.
\Needspace{7\baselineskip}
\subsection{Hessian Projection Fails in the LLM Speedrun Setting}
\label{sec:quadratic_failure_2_llm_speedrun}

\noindent\textbf{Setting.}
We use the 130M-parameter Llama architecture and pretraining data of \citet{wen2026fantastic}. The Adam baseline uses a learning rate of $2\times10^{-3}$, 1,000 warmup steps, a batch size of 256, and a sequence length of 4,096. We use Warmup-Stable-Decay (WSD), allowing us to study Hessian-projected updates at a constant learning rate \citep[cf.\ Appendix~B]{meterez2026defense}. Starting from step 30,000, we apply the River and Valley Mode interventions defined in Section~\ref{sec:quadratic_failure_2_interventions}.

\begin{figure}
    \centering
    \begin{subfigure}[t]{0.284\linewidth}
        \centering
        \includegraphics[width=\linewidth]{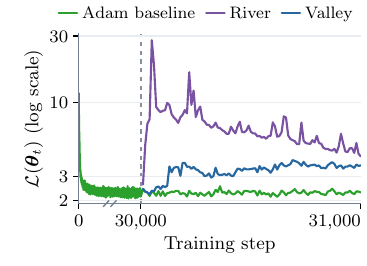}
        \caption{Speedrun loss}
        \label{fig:speedrun_hessian_projection_training_loss}
    \end{subfigure}\hfill%
    \begin{subfigure}[t]{0.234\linewidth}
        \centering
        \includegraphics[width=\linewidth]{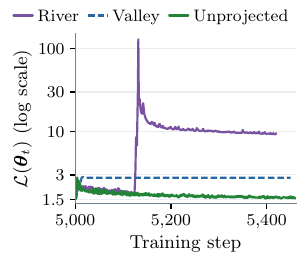}
        \caption{Loss, $\eta=0.1$}
        \label{fig:low_loss_projection_eta_0p1}
    \end{subfigure}\hfill%
    \begin{subfigure}[t]{0.234\linewidth}
        \centering
        \includegraphics[width=\linewidth]{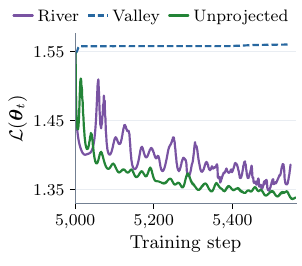}
        \caption{Loss, $\eta=0.04$}
        \label{fig:low_loss_projection_eta_0p04}
    \end{subfigure}\hfill%
    \begin{subfigure}[t]{0.234\linewidth}
        \centering
        \includegraphics[width=\linewidth]{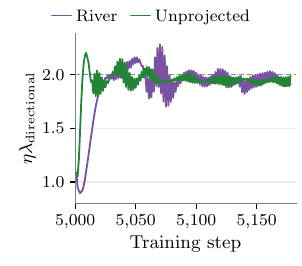}
        \caption{Sharpness, $\eta=0.04$}
        \label{fig:low_loss_directional_sharpness_eta_0p04}
    \end{subfigure}
    \caption{\textbf{Hessian projection fails to isolate stable river dynamics.}
    Panel (a) shows the training loss under River and Valley Modes in the LLM speedrun setting (\Cref{sec:quadratic_failure_2_llm_speedrun}).
    Panels (b\textendash{}c) show the corresponding results under full-batch GD (\Cref{sec:quadratic_failure_2_low_loss}) at $\eta=0.1$ and $\eta=0.04$, respectively.
    Panel (d) compares $\eta\lambda_{\mathrm{directional}}(\bm{\theta}_t)$ between River Mode and unprojected GD at $\eta=0.04$.
    \textbf{Despite removing the sharpest Hessian eigendirection at every step, River Mode either induces severe loss spikes (a\textendash{}b) or fails to accelerate optimization (c), with directional sharpness returning to the stability threshold of 2 (d).}}
    \label{fig:speedrun_hessian_projection}
\end{figure}

\noindent\textbf{Results.}
Surprisingly, both River Mode and Valley Mode substantially increase the training loss, as shown in \cref{fig:speedrun_hessian_projection}(\subref{fig:speedrun_hessian_projection_training_loss}). River Mode produces severe loss spikes, reaching nearly 30, compared with approximately 2.34 for the Adam baseline at the same step. Even Valley Mode, which retains only the sharpest Hessian direction, increases the loss to above 3 and remains substantially worse than the baseline. Thus, neither Hessian-projected update behaves as predicted by the quadratic River--Valley picture.

\subsection{Hessian Projection Fails in Low-Loss Full-Batch GD}
\label{sec:quadratic_failure_2_low_loss}

\noindent\textbf{Motivation and Setting.}
One potential concern is that the failures in Section~\ref{sec:quadratic_failure_2_llm_speedrun} may arise from Adam's adaptive preconditioning, stochastic gradient sampling, or the high-loss regime. To eliminate these confounding factors, we adopt the low-loss full-batch Adam-to-GD setting from Section~\ref{sec:quadratic_failure_1_adam_to_sgd}. Specifically, we first train a 27M-parameter Llama model with full-batch Adam for 5,000 steps, reducing the loss to approximately 1.5, and then switch to full-batch GD on the same fixed 4-TPP dataset. Since switching from Adam to GD cannot exactly reproduce the original Adam loss trajectory, we consider two learning rates, $\eta=0.04$ and $\eta=0.1$, whose unprojected GD loss curves bracket the Adam baseline (Figure~\ref{fig:adam_to_sgd}(\subref{fig:adam_to_sgd_train_loss})).

\noindent\textbf{Valley Mode Behaves as Predicted.}
As shown in Figure~\ref{fig:speedrun_hessian_projection}(\subref{fig:low_loss_projection_eta_0p1}--\subref{fig:low_loss_projection_eta_0p04}), projecting updates onto the top Hessian eigendirection leaves the training loss essentially unchanged, consistent with the quadratic prediction in Section~\ref{sec:quadratic_failure_2_interventions}.

\noindent\textbf{River Mode Fails to Isolate Stable River Dynamics.}
In contrast, River Mode fails at both learning rates, but in different ways. At $\eta=0.1$, removing the sharpest Hessian direction leads to severe loss spikes (Figure~\ref{fig:speedrun_hessian_projection}(\subref{fig:low_loss_projection_eta_0p1})). At $\eta=0.04$, River Mode avoids divergence but provides no acceleration over unprojected GD (Figure~\ref{fig:speedrun_hessian_projection}(\subref{fig:low_loss_projection_eta_0p04})). As the sharpest direction is removed, the second-largest Hessian eigenvalue increases, bringing the directional sharpness back toward 2 (Figure~\ref{fig:speedrun_hessian_projection}(\subref{fig:low_loss_directional_sharpness_eta_0p04})). \textbf{Thus, removing the sharpest Hessian direction does not isolate an oscillation-free river: the remaining directions become sharp again, and the projected dynamics continue to oscillate near the stability threshold, without improving optimization speed.}

Even after eliminating Adam's adaptive preconditioning, stochastic gradient sampling, and the high-loss regime, \textbf{Hessian projection fails to isolate stable river dynamics or accelerate optimization along the river.}

\FloatBarrier

\section{Quadratic Failure III: Limited Loss Reduction Along the Sharpest Hessian Direction}

\noindent\textbf{Motivation.}
Section~\ref{sec:quadratic_failure_2} reveals a surprising failure: projecting out the sharpest Hessian eigendirection does not eliminate oscillations or isolate stable river dynamics. This raises a more fundamental question: \textbf{If the sharpest Hessian direction corresponds to the steep valley walls, and GD oscillates across these walls, why does removing this direction fail to eliminate the oscillations?}

To investigate this question, we visualize the one-dimensional loss landscape along the top Hessian eigenvector and compare it with the gradient direction. Under the conventional River--Valley intuition, we would expect substantial oscillations along the sharpest Hessian direction, rather than finding the model already near the bottom of the corresponding one-dimensional valley.

\subsection{Limited Loss Reduction Along the Sharpest Direction in the LLM Speedrun Setting}
\label{sec:quadratic_failure_3_llm_speedrun}

\noindent\textbf{Setting and Measurement.}
We adopt the 130M Adam speedrun setting from \Cref{sec:quadratic_failure_2_llm_speedrun}. At each checkpoint $\bm{\theta}_t$, we evaluate the one-dimensional loss landscape $\mathcal{L}(\bm{\theta}_t+s\bm{u})$ along two unit directions: the gradient direction and the top Hessian eigenvector. For each direction, we measure the loss reduction from the current checkpoint to the lowest sampled point along the corresponding one-dimensional landscape.

\begin{figure}
    \centering
    \begin{subfigure}[t]{0.327\linewidth}
        \centering
        \includegraphics[width=\linewidth]{figures/landscape_adam_130m_step_30000.pdf}
        \caption{130M Adam speedrun}
        \label{fig:adam_130m_loss_landscape_30000}
    \end{subfigure}\hfill%
    \begin{subfigure}[t]{0.327\linewidth}
        \centering
        \includegraphics[width=\linewidth]{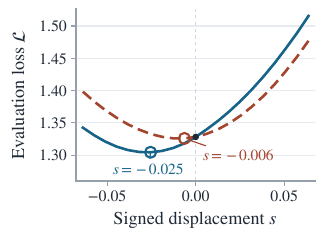}
        \caption{Adam to SGD, LR 0.04}
        \label{fig:gd_27m_loss_landscape_eta_0p04_7000}
    \end{subfigure}\hfill%
    \begin{subfigure}[t]{0.327\linewidth}
        \centering
        \includegraphics[width=\linewidth]{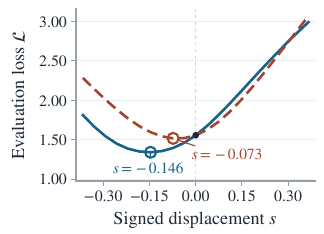}
        \caption{Adam to SGD, LR 0.1}
        \label{fig:gd_27m_loss_landscape_eta_0p1_7000}
    \end{subfigure}\par\smallskip
    \includegraphics[width=\linewidth]{figures/landscape_sec4_legend.pdf}
    \caption{\textbf{Limited loss reduction along the sharpest Hessian direction.}
    We visualize the one-dimensional loss landscapes along the normalized gradient and the top Hessian eigenvector.
    Panel (a) shows step 30{,}000 in the speedrun setting (\cref{sec:quadratic_failure_3_llm_speedrun}), while panels (b--c) show step 7{,}000 in the full-batch GD setting (\cref{sec:quadratic_failure_3_full_batch_gd}) with learning rates of 0.04 and 0.1, respectively.
    Here, $s$ denotes the signed displacement from the current checkpoint.
    The markers indicate the checkpoint and the lowest sampled loss along each direction.
    Despite its larger local curvature, the sharpest Hessian direction offers substantially less loss reduction than the gradient direction.}
    \label{fig:adam_130m_loss_landscapes}
\end{figure}

\noindent\textbf{The Sharpest Direction Is Already Nearly Minimized.}
Surprisingly, as shown in \Cref{fig:adam_130m_loss_landscapes}(\subref{fig:adam_130m_loss_landscape_30000}), although the top Hessian eigendirection exhibits much higher curvature than the gradient direction, the current checkpoint is already located near the bottom of its one-dimensional loss landscape. In contrast, moving along the negative gradient direction substantially reduces the loss.

To quantify this observation, we repeat the measurement at ten checkpoints spanning training steps 21{,}000--30{,}000. As shown in \Cref{tab:one_dimensional_loss_scans}, the mean loss reduction along the gradient direction is $3.14\times10^{-3}$, whereas that along the top Hessian eigenvector is only $3.67\times10^{-6}$.

\textbf{The loss reduction along the sharpest Hessian direction is only 0.12\% of that along the gradient direction.} Thus, despite exhibiting the largest local curvature, the sharpest Hessian direction offers almost no room for further loss reduction in this setting.

\begin{table}
    \centering
    \caption{\textbf{Loss reduction along the gradient and the top eigen-vector of Hessian.}
    We average over ten checkpoints per setting, spanning steps 21{,}000--30{,}000 for the Adam speedrun and steps 5{,}500--10{,}000 for full-batch GD.
    The loss drop is the checkpoint loss minus the lowest sampled loss along each direction.
    The drop ratio is the mean loss drop along the top Hessian eigenvector divided by that along the gradient direction.
    \textbf{Across all three settings, the loss reduction along the sharpest Hessian direction is only a small fraction of that along the gradient direction.}}
    \label{tab:one_dimensional_loss_scans}
    \small
    \begin{tabular*}{\linewidth}{@{\extracolsep{\fill}}lrrrr@{}}
        \toprule
        Setting & Checkpoint loss & \multicolumn{2}{c}{Mean loss drop} & Drop ratio \\
        \cmidrule(lr){3-4}
        & & Gradient & Top Hessian eigenvector & \\
        \midrule
        130M Adam speedrun & 2.2936 & 0.00314 & $3.67\times10^{-6}$ & \textbf{0.12\%} \\
        27M GD, $\eta=0.04$ & 1.3294 & 0.02906 & 0.00484 & \textbf{16.65\%} \\
        27M GD, $\eta=0.1$ & 1.4703 & 0.13519 & 0.02136 & \textbf{15.80\%} \\
        \bottomrule
    \end{tabular*}
\end{table}

\subsection{Limited Loss Reduction Along the Sharpest Direction in Full-Batch GD}
\label{sec:quadratic_failure_3_full_batch_gd}

\noindent\textbf{Motivation and Setting.}
To examine whether this phenomenon persists without Adam's adaptive preconditioning or stochastic gradient sampling, we adopt the low-loss full-batch GD setting from \Cref{sec:quadratic_failure_1_adam_to_sgd}, considering learning rates $\eta=0.04$ and $\eta=0.1$. We repeat the same measurements at ten checkpoints spanning training steps 5{,}500--10{,}000.

\Needspace{6\baselineskip}
\noindent\textbf{Results.}
\Cref{fig:adam_130m_loss_landscapes}(\subref{fig:gd_27m_loss_landscape_eta_0p04_7000}--\subref{fig:gd_27m_loss_landscape_eta_0p1_7000}) shows that moving along the gradient direction again achieves a substantially larger loss reduction than moving along the top Hessian eigenvector. \Cref{tab:one_dimensional_loss_scans} quantifies this difference:
\begin{itemize}
    \item At $\eta=0.04$, the mean loss reductions along the gradient and the top Hessian eigenvector are $0.02906$ and $0.00484$, respectively.
    \item At $\eta=0.1$, the corresponding loss reductions are $0.13519$ and $0.02136$, respectively.
\end{itemize}

Thus, the loss reduction along the sharpest Hessian direction amounts to only 16.65\% and 15.80\% of that along the gradient direction, respectively. At $\eta=0.1$, all ten gradient scans attain their lowest sampled loss inside the scan interval.

\textbf{These observations challenge the conventional River\textendash{}Valley picture in which the sharpest Hessian direction is identified with the dominant oscillatory direction.} Although this direction exhibits the largest local curvature, moving toward its one-dimensional minimum recovers relatively little loss. This provides a possible explanation for the failure of Hessian-projected optimization in \Cref{sec:quadratic_failure_2}: removing the sharpest Hessian direction need not remove the dominant oscillatory component of the optimization dynamics.
\FloatBarrier

\section{Quadratic Failure IV: Model Merging Fails to Replace Learning Rate Decay}
\label{sec:quadratic_failure_4}

\subsection{Model Merging as an Anytime Alternative to Learning Rate Decay}
\label{sec:quadratic_failure_4_anytime_merging}

\noindent\textbf{Prior Work.}
Recent studies have suggested that model merging~\cite{luo2026curriculum} can serve as a competitive alternative to learning rate decay in LLM pretraining. \citet{tian2026wsm} proposed Warmup-Stable-Merge (WSM), which uses weighted checkpoint merging to emulate the effects of various learning rate decay schedules, including cosine and linear decay. They reported that WSM outperforms WSD across multiple benchmarks. Similarly, \citet{meterez2026anytime} showed that constant or horizon-free decaying learning rates combined with weight averaging can achieve final losses comparable to tuned cosine decay in LLM pretraining.

\noindent\textbf{Anytime Pretraining.}
If model merging can reliably replace learning rate decay, it would offer a significant practical advantage. Conventional cosine decay requires specifying the training horizon in advance, while WSD requires deciding when to initiate the final decay phase. In contrast, model merging allows us to maintain a constant learning rate throughout training, obtain a low-loss model for evaluation at any time by averaging checkpoints, and continue training from the original optimizer state without restarting the decay process. \textbf{This would enable anytime LLM pretraining without sacrificing final model quality.}

\noindent\textbf{Predictions from Noisy Quadratic Models.}
The noisy quadratic model~\citep[Appendix~B]{luo2025multipower} also provides strong motivation for model merging. Consider
\begin{equation}
\label{eq:merging_noisy_quadratic}
\mathcal{L}(\bm{\theta})=\frac12(\bm{\theta}-\bm{\theta}^*)^\top H(\bm{\theta}-\bm{\theta}^*),\qquad H\succ0.
\end{equation}
We analyze stochastic gradient descent (SGD):
\begin{equation}
\label{eq:merging_sgd}
\bm{\theta}_{t+1}=\bm{\theta}_t-\eta_t\left[H(\bm{\theta}_t-\bm{\theta}^*)+\bm{\xi}_t\right],
\end{equation}
where the gradient noises $\bm{\xi}_t$ are independent, have zero mean, and satisfy $\mathbb{E}[\bm{\xi}_t\bm{\xi}_t^\top]=\Sigma\succeq0$, with $\Sigma\ne0$. We take the initialization $\bm{\theta}_0$ to be deterministic.

We compare four optimization strategies with the same peak learning rate $0<\eta<2/\lambda_{\max}(H)$:
\begin{equation}
\label{eq:merging_lr_schedules}
\begin{aligned}
\text{Linear:}\quad
\eta_t&=\eta\left(1-\frac{t}{T}\right),\\[3pt]
\text{Cosine:}\quad
\eta_t&=\frac{\eta}{2}\left(1+\cos\frac{\pi t}{T}\right),\\[3pt]
\text{WSD:}\quad
\eta_t&=
\begin{cases}
\eta,&0\le t<T-m,\\
\eta\left(1-\dfrac{t-(T-m)}{m}\right),&T-m\le t<T,
\end{cases}\\[3pt]
\text{Model Merging:}\quad
\eta_t&=\eta,\qquad
\bar{\bm{\theta}}_T=\frac1T\sum_{t=0}^{T-1}\bm{\theta}_t,
\end{aligned}
\end{equation}
where $m=\lceil\rho T\rceil$ and $\rho\in(0,1]$ is the fraction of training devoted to WSD's linear cooldown. The first three methods output the last iterate $\bm{\theta}_T$, whereas model merging outputs $\bar{\bm{\theta}}_T$.

Let $\mathcal{R}_j(T)=\mathbb{E}[\mathcal{L}(\hat{\bm{\theta}}_T^{\,j})-\mathcal{L}^*]$ denote the expected excess loss of method $j$, where $\mathcal{L}^*=\mathcal{L}(\bm{\theta}^*)$.

\begin{theorem}[Convergence Rates of Learning Rate Decay and Model Merging on Noisy Quadratics]
\label{thm:merging_noisy_quadratic}
Under the assumptions above, the four methods satisfy
\begin{equation}
\label{eq:merging_finite_time_rates}
\mathcal{R}_{\mathrm{lin}}(T)=O(T^{-1/2}),\quad
\mathcal{R}_{\mathrm{cos}}(T)=O(T^{-2/3}),\quad
\mathcal{R}_{\mathrm{wsd}}(T)=O(T^{-1/2}),\quad
\mathcal{R}_{\mathrm{merge}}(T)=O(T^{-1}).
\end{equation}
Moreover, the expected excess losses admit the following exact asymptotic expressions as $T\to\infty$:
\begin{equation}
\label{eq:merging_sharp_asymptotics}
\begin{aligned}
\mathcal{R}_{\mathrm{lin}}(T)
&=\frac{\sqrt{\pi\eta}}{8}\operatorname{Tr}(H^{-1/2}\Sigma)\,T^{-1/2}
+o(T^{-1/2}),\\[6pt]
\mathcal{R}_{\mathrm{cos}}(T)
&=\frac{\Gamma(5/3)(3\pi)^{2/3}}{2^{10/3}}\eta^{1/3}
\operatorname{Tr}(H^{-2/3}\Sigma)\,T^{-2/3}
+o(T^{-2/3}),\\[6pt]
\mathcal{R}_{\mathrm{wsd}}(T)
&=\frac{\sqrt{\pi\eta}}{8\sqrt{\rho}}\operatorname{Tr}(H^{-1/2}\Sigma)\,T^{-1/2}
+o(T^{-1/2}),\\[6pt]
\mathcal{R}_{\mathrm{merge}}(T)
&=\frac{\operatorname{Tr}(H^{-1}\Sigma)}{2T}+O(T^{-2}).
\end{aligned}
\end{equation}
Explicit finite-time upper bounds and complete proofs are provided in Appendix~\ref{app:merging_noisy_quadratics}.
\end{theorem}

\noindent\textbf{Remark (Tightness for Every Instance).}
The asymptotic expressions above are equalities up to lower-order terms, rather than merely upper bounds. Since all leading constants are strictly positive, the convergence rates are tight for every fixed admissible instance, not just for a worst-case example.

\noindent\textbf{Implication.}
Theorem~\ref{thm:merging_noisy_quadratic} predicts that uniform model merging asymptotically outperforms all three learning rate decay schedules under the noisy quadratic model:
\begin{equation}
\label{eq:merging_risk_ratio}
\frac{\mathcal{R}_{\mathrm{merge}}(T)}{\mathcal{R}_j(T)}
\longrightarrow 0,\qquad j\in\{\mathrm{lin},\mathrm{cos},\mathrm{wsd}\}.
\end{equation}
Thus, the noisy quadratic model provides strong theoretical motivation for replacing explicit learning rate decay with uniform checkpoint averaging.

\subsection{Model Merging Fails to Replace LR Decay in LLM Speedruns}
\label{sec:quadratic_failure_4_llm_speedruns}

\noindent\textbf{Setting.}
Motivated by the theoretical results in \cref{sec:quadratic_failure_4_anytime_merging}, we investigate whether model merging can replace learning rate decay in LLM pretraining. We adopt the 520M-parameter LLM speedrun setting from \citet{wen2026fantastic}, following their model architecture, pretraining data, and training hyperparameters, except that we replace cosine decay with WSD to enable controlled comparisons between model merging and learning rate decay. The reference run maintains a constant learning rate of $2\times10^{-3}$ after warmup. Starting from the same checkpoint at step 50,000, we compare two strategies under matched training budgets:
\begin{itemize}
    \item \textbf{Learning Rate Decay:} linearly decay the learning rate to zero over the next 1,000, 2,000, 5,000, 10,000, or 20,000 training steps.
    \item \textbf{Model Merging:} continue training at the constant learning rate for the same number of steps and uniformly average the checkpoints along the resulting trajectory.
\end{itemize}

For model merging, we vary both the temporal coverage $C$ and the checkpoint interval $\Delta$. Specifically, the merged model is
\begin{equation}
\label{eq:speedrun_model_merging}
\bar{\bm{\theta}}_{t_0+C}=\frac{1}{C/\Delta+1}\sum_{j=0}^{C/\Delta}\bm{\theta}_{t_0+j\Delta},\qquad t_0=50{,}000.
\end{equation}
\cref{fig:merging_speedruns}(\subref{fig:merging_speedruns_lr}--\subref{fig:merging_speedruns_loss}) shows the learning rate schedules and their corresponding evaluation losses, while \cref{fig:merging_speedruns}(\subref{fig:merging_speedruns_merged_loss}) shows how the merged loss evolves with increasing coverage under different checkpoint intervals.

\begingroup
\setlength{\intextsep}{6pt plus 2pt minus 1pt}
\begin{figure}
    \centering
    \captionsetup[subfigure]{position=bottom}
    \begin{subfigure}[t]{0.325\linewidth}
        \centering
        \includegraphics[width=\linewidth]{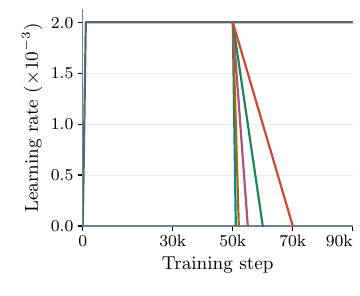}
        \caption{LR}
        \label{fig:merging_speedruns_lr}
    \end{subfigure}\hfill
    \begin{subfigure}[t]{0.325\linewidth}
        \centering
        \includegraphics[width=\linewidth]{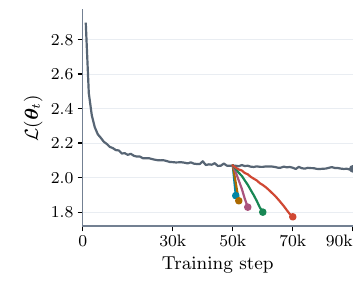}
        \caption{Pretraining loss}
        \label{fig:merging_speedruns_loss}
    \end{subfigure}\hfill
    \begin{subfigure}[t]{0.325\linewidth}
        \centering
        \includegraphics[width=\linewidth]{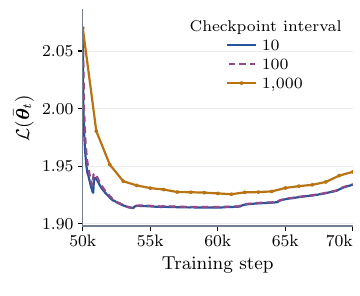}
        \caption{Merged loss}
        \label{fig:merging_speedruns_merged_loss}
    \end{subfigure}
    \par\smallskip
    \includegraphics[width=\linewidth]{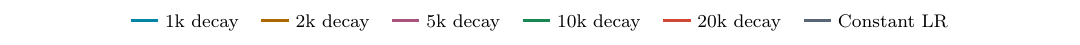}
    \caption{\textbf{Model merging fails to recover the benefits of learning rate decay.}
    All runs share the same 520M-parameter LLM checkpoint at step 50,000.
    Panels (a\textendash{}b) show the learning rate schedules and their corresponding evaluation losses.
    Panel (c) shows the evaluation loss of models obtained by uniformly averaging checkpoints from step 50,000 through the indicated training step, with different checkpoint intervals.}
    \label{fig:merging_speedruns}
\end{figure}

\begin{table}
    \centering
    \caption{\textbf{Model merging vs.\ learning rate decay.}
    As shown, even a 1,000-step learning rate decay outperforms every merging configuration reported in this table,
    including those covering 20,000 training steps.}
    \label{tab:merging_llm_speedruns}
    \label{tab:decay_merging_comparison}
    \small
    \setlength{\tabcolsep}{9pt}
    \begin{tabular}{@{}crrrrr@{}}
        \toprule
        \textbf{Coverage / Decay steps} & \textbf{Interval} & \textbf{\# Ckpts} & \textbf{Merged loss} & \textbf{Decay loss} & \textbf{Best gap} \\
        \midrule
        \multirow[c]{2}{*}[1.07pt]{\large\textbf{1,000}} & 10 & 101 & 1.938861 & \multirow[c]{2}{*}[0.18pt]{1.896095} & \multirow[c]{2}{*}[0.18pt]{0.042766} \\
         & 100 & 11 & 1.941809 &  &  \\
        \midrule[0.35pt]
        \multirow[c]{2}{*}[1.07pt]{\large\textbf{2,000}} & 10 & 201 & 1.922792 & \multirow[c]{2}{*}[0.18pt]{1.866165} & \multirow[c]{2}{*}[0.18pt]{0.056626} \\
         & 100 & 21 & 1.924037 &  &  \\
        \midrule[0.35pt]
        \multirow[c]{3}{*}[1.07pt]{\large\textbf{5,000}} & 10 & 501 & 1.915138 & \multirow[c]{3}{*}[0.18pt]{1.829354} & \multirow[c]{3}{*}[0.18pt]{0.085784} \\
         & 100 & 51 & 1.915604 &  &  \\
         & 1,000 & 6 & 1.930984 &  &  \\
        \midrule[0.35pt]
        \multirow[c]{3}{*}[1.07pt]{\large\textbf{10,000}} & 10 & 1,001 & 1.914129 & \multirow[c]{3}{*}[0.18pt]{1.800580} & \multirow[c]{3}{*}[0.18pt]{0.113549} \\
         & 100 & 101 & 1.914553 &  &  \\
         & 1,000 & 11 & 1.926390 &  &  \\
        \midrule[0.35pt]
        \multirow[c]{3}{*}[1.07pt]{\large\textbf{20,000}} & 10 & 2,001 & 1.933961 & \multirow[c]{3}{*}[0.18pt]{1.773463} & \multirow[c]{3}{*}[0.18pt]{0.160498} \\
         & 100 & 201 & 1.934249 &  &  \\
         & 1,000 & 21 & 1.945084 &  &  \\
        \bottomrule
    \end{tabular}
\end{table}
\endgroup

\noindent\textbf{Coverage Matters More Than Checkpoint Density.}
As shown in \cref{fig:merging_speedruns}(\subref{fig:merging_speedruns_merged_loss}) and \cref{tab:merging_llm_speedruns}, increasing the number of checkpoints within a fixed merging window provides little benefit once the checkpoints are sufficiently dense. For example, at a coverage of 10,000 steps, merging 101 checkpoints achieves an evaluation loss of 1.9146, while merging 1,001 checkpoints improves the loss by only 0.0004. In contrast, extending the coverage from 1,000 to 10,000 steps at a fixed interval of 10 reduces the merged loss from 1.9389 to 1.9141. These results suggest that model merging performance depends more strongly on temporal coverage than on checkpoint density. This behavior is difficult to explain through a simple noise-averaging picture that treats checkpoints as independent noisy estimates of a common optimum, highlighting the importance of temporal correlations along the optimization trajectory.

\noindent\textbf{Longer Coverage Does Not Necessarily Improve Model Merging.}
Surprisingly, the merged loss does not decrease monotonically as the coverage increases. As shown in \cref{fig:merging_speedruns}(\subref{fig:merging_speedruns_merged_loss}), the merged loss initially decreases rapidly, plateaus, and eventually increases across all three checkpoint intervals. At an interval of 10, extending the coverage from 10,000 to 20,000 steps increases the merged loss from 1.9141 to 1.9340, despite approximately doubling the number of checkpoints. Thus, averaging over a longer training trajectory does not necessarily yield a better model.

\noindent\textbf{Model Merging Fails to Match Learning Rate Decay.}
\cref{tab:merging_llm_speedruns} shows that learning rate decay consistently outperforms model merging under every tested training budget. Moreover, the performance gap grows substantially with the training budget, from 0.0428 at 1,000 steps to 0.1605 at 20,000 steps.

Remarkably, even a 1,000-step learning rate decay achieves an evaluation loss of 1.8961, outperforming the best merged loss of 1.9141 among all configurations in \cref{tab:merging_llm_speedruns}, including those with up to 20,000 additional training steps.

\textbf{These observations stand in sharp contrast to the theoretical advantage of model merging on noisy quadratic models.} While model merging achieves a faster asymptotic convergence rate than learning rate decay in \cref{thm:merging_noisy_quadratic}, this advantage does not translate into better optimization in our LLM pretraining setting. Increasing either the number of checkpoints or the temporal coverage fails to recover the full benefits of learning rate decay.

\FloatBarrier

\subsection{Model Merging Cannot Recover the Full Benefits of Learning Rate Decay, Even Without Stochastic Gradient Noise}
\label{sec:quadratic_failure_4_without_stochastic_noise}

\noindent\textbf{Motivation and Setting.}
Under the conventional River--Valley picture, both model merging and learning rate decay can reduce the loss by suppressing oscillations across the valley. To understand whether model merging can recover the benefits of learning rate decay when these oscillations arise entirely from deterministic optimization dynamics, we adopt the low-loss full-batch GD setting from \cref{sec:quadratic_failure_1_adam_to_sgd}, with learning rates $\eta=0.04$ and $\eta=0.1$.

Following the comparison protocol in \cref{sec:quadratic_failure_4_llm_speedruns}, we branch from step 9,000 and either linearly decay the learning rate to zero over the next 1,000 steps or maintain the constant learning rate and uniformly merge checkpoints over the same interval. We consider checkpoint intervals of 10 and 100 steps, corresponding to 101 and 11 checkpoints, respectively.

\begingroup
\setlength{\intextsep}{4pt plus 2pt minus 1pt}
\begin{figure}
    \centering
    \captionsetup{skip=5pt}
    \captionsetup[subfigure]{skip=4pt}
    \begin{subfigure}[t]{0.325\linewidth}
        \centering
        \includegraphics[width=\linewidth]{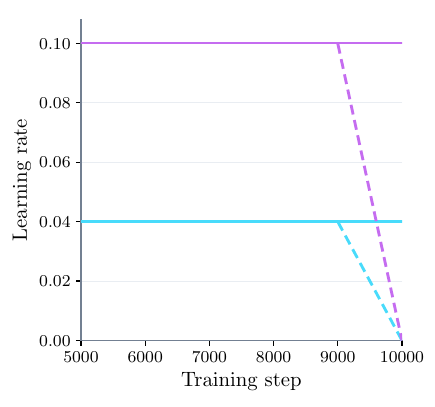}
        \caption{LR}
        \label{fig:full_batch_lr_decay_lr}
    \end{subfigure}\hfill
    \begin{subfigure}[t]{0.325\linewidth}
        \centering
        \includegraphics[width=\linewidth]{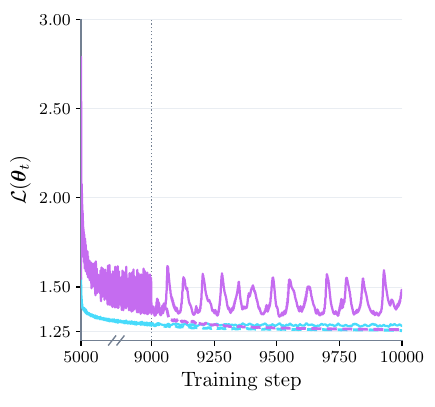}
        \caption{Training loss}
        \label{fig:full_batch_lr_decay_train_loss}
    \end{subfigure}\hfill
    \begin{subfigure}[t]{0.325\linewidth}
        \centering
        \includegraphics[width=\linewidth]{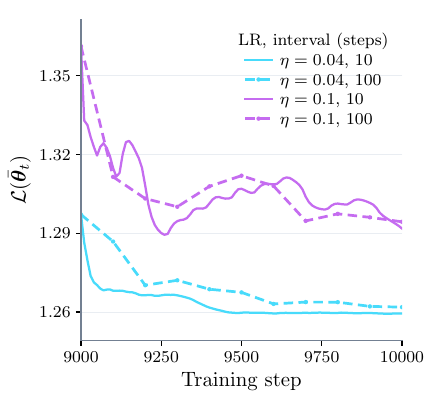}
        \caption{Merged loss}
        \label{fig:full_batch_lr_decay_merged_loss}
    \end{subfigure}\par
    \includegraphics[width=\linewidth]{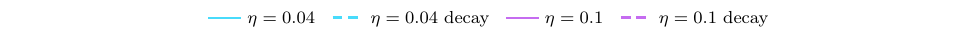}
    \caption{\textbf{Model merging fails to recover the full benefits of learning rate decay even without stochastic gradient noise.}
    We adopt the full-batch GD setting from \cref{sec:quadratic_failure_1_adam_to_sgd}.
    Panels (a\textendash{}b) show the learning rate schedules and their corresponding training losses, with linear decay starting at step 9,000.
    Panel (c) shows the training loss of models obtained by uniformly averaging checkpoints from step 9,000 through the indicated training step.}
    \label{fig:full_batch_lr_decay}
\end{figure}

\begin{table}
    \centering
    \caption{\textbf{Model merging vs.\ learning rate decay in full-batch GD.}
    All comparisons use the same training window from step 9,000 to 10,000.
    Best gap denotes the difference between the best measured merged loss and the corresponding decay loss.
    \textbf{Even in the absence of stochastic gradient noise, model merging underperforms learning rate decay at both learning rates}}
    \label{tab:full_batch_merging_decay}
    \small
    \setlength{\tabcolsep}{9pt}
    \begin{tabular}{@{}crrrrr@{}}
        \toprule
        \textbf{LR} & \textbf{Interval} & \textbf{\# Ckpts} & \textbf{Merged loss} & \textbf{Decay loss} & \textbf{Best gap} \\
        \midrule
        \multirow[c]{2}{*}[1.07pt]{\large\textbf{0.04}} & 10 & 101 & 1.259435 & \multirow[c]{2}{*}[0.18pt]{1.254970} & \multirow[c]{2}{*}[0.18pt]{0.004466} \\
        & 100 & 11 & 1.261848 & &  \\
        \midrule[0.35pt]
        \multirow[c]{2}{*}[1.07pt]{\large\textbf{0.1}} & 10 & 101 & 1.291777 & \multirow[c]{2}{*}[0.18pt]{1.259606} & \multirow[c]{2}{*}[0.18pt]{0.032171} \\
        & 100 & 11 & 1.294321 & &  \\
        \bottomrule
    \end{tabular}
\end{table}
\endgroup
\FloatBarrier

\noindent\textbf{Model Merging Still Underperforms Learning Rate Decay.}
As shown in \mbox{\cref{fig:full_batch_lr_decay}(\subref{fig:full_batch_lr_decay_train_loss}--\subref{fig:full_batch_lr_decay_merged_loss})}, model merging substantially reduces the loss, particularly at $\eta=0.1$, where the constant-learning-rate trajectory exhibits pronounced deterministic oscillations. Nevertheless, it fails to match the performance of learning rate decay at either learning rate.

Specifically, as shown in \cref{tab:full_batch_merging_decay}, at $\eta=0.04$, the best merged model achieves a training loss of 1.2594, compared with 1.2550 after learning rate decay. At $\eta=0.1$, the gap becomes substantially larger: the best merged model achieves a loss of 1.2918, whereas learning rate decay achieves 1.2596. Consistent with \cref{sec:quadratic_failure_4_llm_speedruns}, increasing the number of checkpoints provides only marginal improvements.

\textbf{Even in the complete absence of stochastic gradient noise, model merging cannot recover the full benefits of learning rate decay.} These results suggest that the benefits of learning rate decay extend beyond suppressing stochastic gradient noise and cannot be fully reproduced by simply averaging across deterministic oscillations.

\section{Beyond Quadratics: Separable Logistic Regression and Hessian Rotation}
\label{sec:hessian_rotation}

The preceding sections reveal several counter-intuitive phenomena in LLM optimization that cannot be adequately explained by classical quadratic models. To understand how these phenomena arise, we turn to separable logistic regression, one of the simplest nonquadratic learning problems. Surprisingly, \textbf{all of these phenomena can be reproduced even in this simple model, with rapid Hessian eigenvector rotation playing a central role.}

\subsection{Separable Logistic Regression with Large Learning Rates}
\label{sec:separable_logistic_large_lr}

\noindent\textbf{Separable Logistic Regression.}
Consider binary logistic regression with $n$ training examples $(\bm{x}_i,y_i)\in\mathbb R^d\times\{-1,+1\}$, where $\|\bm{x}_i\|\le1$. The loss is
\begin{equation}
\label{eq:logistic_empirical_loss}
\mathcal{L}(\bm{\theta})=\frac1n\sum_{i=1}^{n}\log\left(1+e^{-y_i\bm{x}_i^\top\bm{\theta}}\right).
\end{equation}
We assume the data are linearly separable, with maximum margin
\begin{equation}
\label{eq:logistic_max_margin}
\gamma=\max_{\|\bm{u}\|=1}\min_{i\in[n]}y_i\bm{x}_i^\top\bm{u}>0.
\end{equation}
Let $\bm{u}^*$ denote a unit max-margin direction. Researchers typically decompose the parameters into the max-margin direction and its orthogonal complement:
\begin{equation}
\label{eq:logistic_max_margin_decomposition}
\bm{\theta}_t=w_t\bm{u}^*+\bar{\bm{\theta}}_t,\qquad
w_t=\langle\bm{\theta}_t,\bm{u}^*\rangle,\qquad
\bar{\bm{\theta}}_t\perp\bm{u}^*.
\end{equation}

\begin{figure}
    \centering
    \edef\logisticpanelheight{\the\dimexpr0.280\textwidth\relax}
    \captionsetup[subfigure]{font=footnotesize}
    \begin{subfigure}[t]{0.270\textwidth}
        \centering
        \includegraphics[height=\logisticpanelheight]{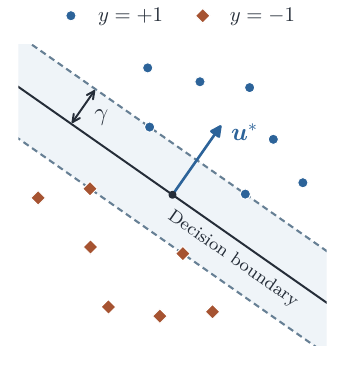}
        \caption{Maximum margin}
        \label{fig:logistic_max_margin}
    \end{subfigure}\hfill
    \begin{subfigure}[t]{0.411\textwidth}
        \centering
        \includegraphics[height=\logisticpanelheight]{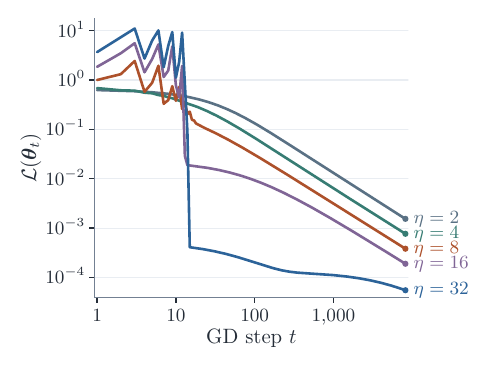}
        \caption{Training loss}
        \label{fig:logistic_large_step_loss}
    \end{subfigure}\hfill
    \begin{subfigure}[t]{0.310\textwidth}
        \centering
        \includegraphics[height=\logisticpanelheight]{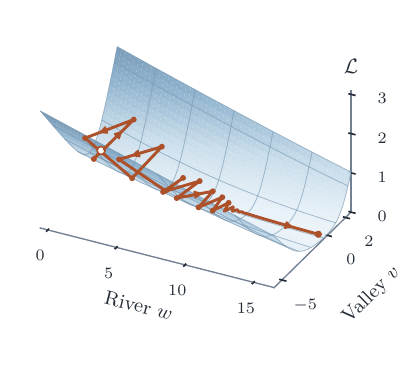}
        \caption{Logistic regression loss landscape}
        \label{fig:logistic_large_step_geometry}
    \end{subfigure}
    \caption{\textbf{Large-step gradient descent on separable logistic regression.}
    (a) The max-margin direction $\bm{u}^*$ and margin $\gamma$.
    (b) On the four-point dataset of \citet[Figure~1(a)]{wu2024large}, large learning rates induce an initial non-monotonic Edge-of-Stability phase, followed by a monotonic Descent-Lemma phase.
    (c) On the same dataset, the first 80 GD steps at $\eta=8$ oscillate across the valley while making progress along the max-margin (river) direction.}
    \label{fig:logistic_large_step_dynamics}
\end{figure}

\noindent\textbf{Large-Learning-Rate Dynamics.}
Previous studies have established several surprising properties of gradient descent on separable logistic regression that sharply contrast with classical quadratic intuition. We summarize these results below.

\begin{theorem}[Established Results on Large-Step Separable Logistic Regression]
\label{thm:logistic_large_step_prior_work}
\normalfont
Consider gradient descent with a constant learning rate $\eta>0$ on the separable logistic loss defined above.
\begin{enumerate}
    \item \textbf{Convergence with Arbitrarily Large Learning Rates.}
    Unlike quadratic models, where excessively large learning rates cause divergence, GD on separable logistic regression converges to zero loss for any constant $\eta>0$~\citep{wu2023implicit,wu2024large}:
    \begin{equation}
    \lim_{t\to\infty}\mathcal{L}(\bm{\theta}_t)=0.
    \end{equation}

    \item \textbf{Two-Phase Dynamics.}
    As illustrated in Figure~\ref{fig:logistic_large_step_dynamics}(\subref{fig:logistic_large_step_loss}), training with large learning rates typically exhibits two phases. During the initial \textit{Edge-of-Stability (EoS) phase}, the loss oscillates non-monotonically. In the subsequent \textit{Descent-Lemma phase}, the curvature becomes sufficiently small, and the loss decreases monotonically. In particular, once $\mathcal{L}(\bm{\theta}_t)\le1/\eta$, we have
    \begin{equation}
    \eta\lambda_{\max}(H_t)\le\eta\mathcal{L}(\bm{\theta}_t)\le1<2,
    \end{equation}
    and monotone descent is guaranteed thereafter~\citep{wu2024large}.

    \item \textbf{Phase Transition Time.}
    The transition from the EoS phase to the Descent-Lemma phase occurs in finite time. For fixed $n$ and sufficiently small positive margin $\gamma$, the worst-case transition time over separable datasets satisfies
    \begin{equation}
    \Theta\!\left((\log\eta)^{\min\{n-2,d-2\}}\right),\qquad \eta\to\infty.
    \end{equation}
    In particular, the worst-case transition time is $\Theta(1)$ when $n=2$ or $d=2$, and grows at most polylogarithmically with the learning rate in higher dimensions~\citep{wen2026tight}.

    \item \textbf{River\textendash{}Valley Dynamics.}
    The max-margin direction $\bm{u}^*$ can be viewed as the \textit{river direction}, along which GD continuously makes progress. Meanwhile, the remaining $d-1$ orthogonal directions can exhibit large oscillations. Under standard support-vector nondegeneracy assumptions, the forward progress and transverse amplitude satisfy
    \begin{equation}
    \begin{aligned}
    \text{River progress:}\qquad
    w_t&\ge\frac1\gamma\log\left(\frac{\eta\gamma^2t}{2n}\right),\\[6pt]
    \text{Valley amplitude:}\qquad
    \sup_{t\ge0}\|\bar{\bm{\theta}}_t\|&=O(1+\eta).
    \end{aligned}
    \end{equation}
    The transverse dynamics remain bounded, with a bound that grows at most linearly with the learning rate.
    The implicit constant depends only on the dataset, and the bound holds for every $\eta>0$~\citep[Lemma~B.3]{wu2023implicit}.
    The transverse component ultimately converges to a fixed point~\citep{wu2023implicit}.
\end{enumerate}
\end{theorem}

In the following sections, we show that all these counter-intuitive phenomena can be reproduced in perhaps the simplest logistic regression model, with only two training examples.

\subsection{Persistent Supercritical Sharpness and Hessian Rotation}
\label{sec:persistent_supercritical_sharpness}

\begin{theorem}[Arbitrarily Long Supercritical Sharpness and Hessian Rotation]
\label{thm:persistent_supercritical_sharpness}
\normalfont
Consider the two-sample separable logistic regression problem
\begin{equation}
\bm{x}_1=\left(\sqrt{\frac{3}{8}},\sqrt{\frac{5}{8}}\right),\qquad
\bm{x}_2=\left(\sqrt{\frac{3}{8}},-\sqrt{\frac{5}{8}}\right),\qquad y_1=y_2=1,
\end{equation}
with the average logistic loss
\begin{equation}
\mathcal{L}(\bm{\theta})=\frac12\sum_{i=1}^{2}\log\left(1+e^{-\bm{x}_i^\top\bm{\theta}}\right),\qquad
\bm{\theta}=(w,\bar w).
\end{equation}
For any integer $T\ge1$ and any $K>2$, there exists $\eta_0(T,K)<\infty$ such that, for every learning rate $\eta\ge\eta_0(T,K)$, one can choose an initialization $\bm{\theta}_0$ for which full-batch gradient descent satisfies the following properties (see Appendix~\ref{app:supercritical_sharpness_proof} for the proof):

\begin{enumerate}
    \renewcommand{\labelenumi}{\textbf{(\roman{enumi})}}

    \item \textbf{Persistent Supercritical Sharpness with Loss Reduction.}
    For all $t=0,\ldots,T$,
    \begin{equation}
    \eta\lambda_{\max}(H_t)>K>2,\qquad H_t=\nabla^2\mathcal{L}(\bm{\theta}_t).
    \end{equation}
    Nevertheless, the loss decreases by more than half:
    \begin{equation}
    \mathcal{L}(\bm{\theta}_T)<\frac12\mathcal{L}(\bm{\theta}_0).
    \end{equation}

    \item \textbf{Cross-River Oscillations.}
    GD crosses the river $\bar w=0$ at every iteration:
    \begin{equation}
    \bar w_t\bar w_{t+1}<0,\qquad t=0,\ldots,T-1.
    \end{equation}
    Consequently, the two training examples alternate as the unique minimum-margin example at every iteration.

    \item \textbf{Large Hessian Eigenvector Rotation.}
    Let $\bm{v}_t$ denote a unit top eigenvector of $H_t$. The rotation angle between consecutive top Hessian eigendirections satisfies
    \begin{equation}
    \arccos\left(\left|\bm{v}_t^\top\bm{v}_{t+1}\right|\right)>75^\circ,\qquad t=0,\ldots,T-1.
    \end{equation}
\end{enumerate}
\end{theorem}

\noindent\textbf{Hessian Rotation.}
Theorem~\ref{thm:persistent_supercritical_sharpness} reveals a key mechanism behind persistent $\eta\lambda_{\max}(H_t)\gg2$ without divergence: \textbf{the sharpest Hessian eigendirection rotates dramatically as GD repeatedly crosses the river.} In the classical quadratic River--Valley picture, GD oscillates across the valley while the sharpest Hessian eigendirection remains fixed. Surprisingly, in logistic regression, each river crossing can dramatically rotate the sharpest Hessian eigendirection itself, as illustrated in Figure~\ref{fig:supercritical_hessian_rotation}.

\begingroup
\setlength{\intextsep}{7pt plus 2pt minus 1pt}
\begin{figure}[!htbp]
    \centering
    \captionsetup{skip=6pt}
    \includegraphics[width=\linewidth]{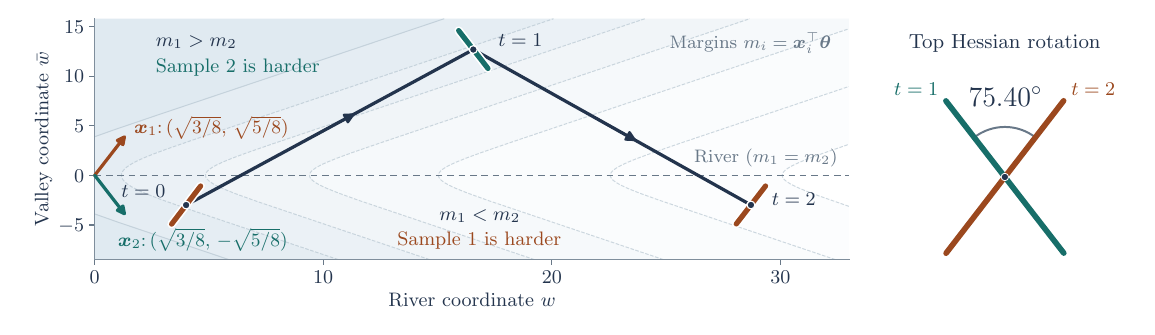}
    \caption{\textbf{Dramatic Hessian rotation at each river crossing.}
    On the two-sample logistic regression problem in Theorem~\ref{thm:persistent_supercritical_sharpness} ($\eta=84$, $\bm{\theta}_0=(4,-3)$), GD repeatedly crosses the river, causing the minimum-margin (hard) example to alternate between the two samples.
    Consequently, the dominant Hessian eigendirection rotates dramatically at each step, rather than remaining fixed as in quadratic models.
    The right illustration shows a rotation of $75.40^\circ$ between consecutive top Hessian eigendirections.}
    \label{fig:supercritical_hessian_rotation}
\end{figure}
\endgroup

To understand why, consider the Hessian of logistic regression. Let $q_{i,t}=(1+e^{y_i\bm{x}_i^\top\bm{\theta}_t})^{-1}$. Then,
\begin{equation}
H_t=\frac1n\sum_{i=1}^{n}q_{i,t}(1-q_{i,t})\bm{x}_i\bm{x}_i^\top.
\end{equation}

Unlike quadratic models, the relative contributions of different training examples to the Hessian change throughout optimization. As GD oscillates across the river, different examples can successively dominate the local curvature. In the two-sample dynamics of Theorem~\ref{thm:persistent_supercritical_sharpness}, every river crossing switches the minimum-margin example between $\bm{x}_1$ and $\bm{x}_2$. At large learning rates, the Hessian becomes dominated by the current hard example:
\begin{equation}
H_t\approx\frac12 q_{i_t,t}(1-q_{i_t,t})\bm{x}_{i_t}\bm{x}_{i_t}^\top,
\end{equation}
where $i_t$ denotes the minimum-margin example. Consequently, \textbf{every river crossing switches the dominant Hessian direction}, producing a rotation angle approaching
\begin{equation}
\arccos\left(\left|\bm{x}_1^\top\bm{x}_2\right|\right)=\arccos\frac14\approx75.52^\circ.
\end{equation}

This explains the striking behavior in Theorem~\ref{thm:persistent_supercritical_sharpness}: although the learning rate multiplied by the maximal Hessian eigenvalue remains arbitrarily large, the corresponding eigendirection changes dramatically at every step. In a quadratic model, supercritical curvature repeatedly amplifies deviations along the same fixed direction. In logistic regression, however, the direction of maximal curvature need not persist from one step to the next.

\Needspace{7\baselineskip}
\noindent\textbf{Beyond Quadratic Intuition.}
Remarkably, neither nonconvexity, high dimensionality, nor stochasticity is required for these phenomena to arise. The underlying mechanism---different training examples successively dominating the Hessian---is a natural feature of nonquadratic learning objectives. This suggests that seemingly counter-intuitive phenomena in LLM optimization may be natural consequences of nonquadratic dynamics, and that our optimization intuition has been overly shaped by the special case of \mbox{fixed-Hessian quadratic models}.

\FloatBarrier

\subsection{Rapid Hessian Eigenvector Rotation in LLM Pretraining}
\label{sec:llm_pretraining_hessian_rotation}

In this section, we investigate whether the dramatic Hessian eigenvector rotation established in Theorem~\ref{thm:persistent_supercritical_sharpness} also occurs in LLM pretraining.

\noindent\textbf{Hessian Rotation in the LLM Speedrun Setting.}
We adopt the 130M Adam speedrun setting from Section~\ref{sec:quadratic_failure_2_llm_speedrun}. For each of the four leading Hessian eigenvectors, we measure the rotation angle between consecutive training steps:
\begin{equation}
\label{eq:llm_hessian_eigenvector_rotation_angle}
\arccos\left(\left|\bm{v}_i(H_t)^\top\bm{v}_i(H_{t+1})\right|\right),\qquad i=1,\ldots,4.
\end{equation}

\begingroup
\setlength{\intextsep}{7pt plus 2pt minus 1pt}
\captionsetup{skip=5pt}
\begin{figure}
    \centering
    \begin{subfigure}[t]{0.283\linewidth}
        \centering
        \includegraphics[width=\linewidth]{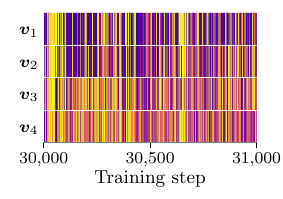}
        \caption{Adam, $\eta=0.002$}
        \label{fig:llm_hessian_rotation_adam}
    \end{subfigure}\hspace{0.012\linewidth}%
    \begin{subfigure}[t]{0.283\linewidth}
        \centering
        \includegraphics[width=\linewidth]{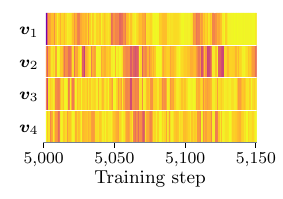}
        \caption{$\eta=0.1$}
        \label{fig:llm_hessian_rotation_eta_0p1}
    \end{subfigure}\hspace{0.012\linewidth}%
    \begin{subfigure}[t]{0.283\linewidth}
        \centering
        \includegraphics[width=\linewidth]{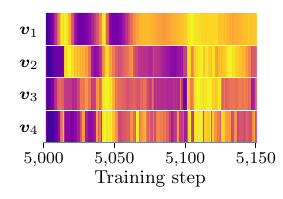}
        \caption{$\eta=0.04$}
        \label{fig:llm_hessian_rotation_eta_0p04}
    \end{subfigure}\hspace{0.012\linewidth}%
    \begin{minipage}[t]{0.10\linewidth}
        \centering
        \includegraphics[width=\linewidth]{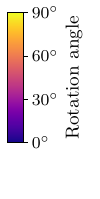}
    \end{minipage}
    \caption{\textbf{Rotation angles of the four leading Hessian eigenvectors during LLM pretraining.}
    Rotation is logged at one-step intervals in the 130M Adam speedrun (a) and 27M full-batch GD (b--c).}
    \label{fig:llm_hessian_rotation}
\end{figure}

\begin{table}
    \centering
    \caption{\textbf{Mean Hessian eigenvector rotation angles.}
    Each Top-$k$ entry averages over the leading $k$ eigenvectors and the steps plotted for that setting.}
    \label{tab:llm_hessian_mean_rotation}
    \small
    \begin{tabular*}{0.76\linewidth}{@{\extracolsep{\fill}}lrrrr@{}}
        \toprule
        Setting & Top-1 & Top-2 & Top-3 & Top-4 \\
        \midrule
        130M Adam speedrun & $40.6^\circ$ & $42.6^\circ$ & $47.0^\circ$ & $49.3^\circ$ \\
        27M GD, $\eta=0.04$ & $62.6^\circ$ & $59.5^\circ$ & $58.1^\circ$ & $57.1^\circ$ \\
        27M GD, $\eta=0.1$ & $\bm{79.2^\circ}$ & $76.6^\circ$ & $77.3^\circ$ & $77.7^\circ$ \\
        \bottomrule
    \end{tabular*}
\end{table}
\endgroup

As shown in \mbox{Figure~\ref{fig:llm_hessian_rotation}(\subref{fig:llm_hessian_rotation_adam})} and Table~\ref{tab:llm_hessian_mean_rotation}, the top Hessian eigendirection rotates by an average of $40.6^\circ$ in a single optimization step. Across the four leading eigenvectors, the mean rotation angle reaches $49.3^\circ$. Thus, rapid Hessian rotation occurs in conventional LLM pretraining and is not restricted to the sharpest eigendirection.

\noindent\textbf{Hessian Rotation in Full-Batch GD.}
One potential concern is that the observed Hessian rotation may arise from changing training batches rather than the optimization dynamics on a fixed loss landscape. To eliminate this confounding factor, we adopt the low-loss 27M full-batch GD setting from Section~\ref{sec:quadratic_failure_1_adam_to_sgd}, where the training dataset remains fixed throughout optimization.

Surprisingly, Hessian rotation remains dramatic even under deterministic full-batch GD. As shown in \mbox{Figure~\ref{fig:llm_hessian_rotation}(\subref{fig:llm_hessian_rotation_eta_0p1}--\subref{fig:llm_hessian_rotation_eta_0p04})} and Table~\ref{tab:llm_hessian_mean_rotation}, at $\eta=0.1$, the top Hessian eigendirection rotates by an average of $79.2^\circ$ per step, with a mean rotation angle of $77.7^\circ$ across the four leading eigenvectors. Even at the smaller learning rate of $\eta=0.04$, the corresponding angles reach $62.6^\circ$ and $57.1^\circ$, respectively.

\textbf{Thus, the dramatic Hessian eigenvector rotation established theoretically in two-dimensional logistic regression is also observed in high-dimensional LLM optimization.} Unlike the fixed curvature directions in quadratic models, the sharpest directions in LLM optimization can become nearly orthogonal to their previous orientations within a single optimization step.

\FloatBarrier

\subsection{Hessian Eigdirections Lose Their Stability at Large Learning Rates}
\label{sec:hessian_gradient_stability}

In this section, we investigate the stability of first- and second-order information at different learning rates. At small learning rates, Hessian eigendirections remain relatively stable compared with the gradient direction, allowing curvature information to potentially stabilize optimization updates. At large learning rates, however, this advantage becomes less apparent, as both the gradient and Hessian eigendirections change dramatically within a single optimization step.

\noindent\textbf{Setting and Measurement.}
We adopt the low-loss full-batch GD setting from \cref{sec:quadratic_failure_1_adam_to_sgd} and sweep the learning rate $\eta\in\{0.004,0.01,0.02,0.04,0.1\}$. Let $\bm{g}_t=\nabla\mathcal{L}(\bm{\theta}_t)$ and $\bm{v}_t=\bm{v}_1(H_t)$ denote the gradient and the top Hessian eigenvector, respectively. We measure their one-step rotation angles:
\begin{equation}
    \phi_t^g=\arccos\left(\frac{\bm{g}_t^\top\bm{g}_{t+1}}{\lVert\bm{g}_t\rVert\lVert\bm{g}_{t+1}\rVert}\right),
    \qquad
    \phi_t^H=\arccos\left(\left|\bm{v}_t^\top\bm{v}_{t+1}\right|\right).
\end{equation}

Since Hessian eigenvectors are defined up to sign, their rotation angles range from $0^\circ$ to $90^\circ$, whereas gradient rotation angles range from $0^\circ$ to $180^\circ$.

\begin{figure}[!htbp]
    \centering
    \captionsetup{skip=5pt}
    \captionsetup[subfigure]{skip=4pt}
    \begin{subfigure}[t]{0.325\linewidth}
        \centering
        \includegraphics[width=\linewidth]{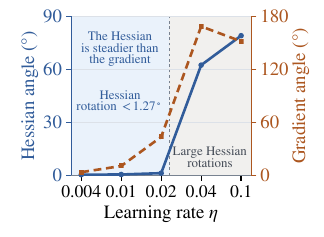}
        \caption{27M full-batch GD}
        \label{fig:hessian_gradient_rotation_lr}
    \end{subfigure}\hfill
    \begin{subfigure}[t]{0.325\linewidth}
        \centering
        \includegraphics[width=\linewidth]{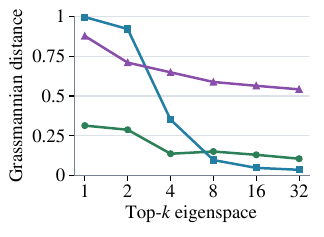}
        \caption{Hessian}
        \label{fig:hessian_gradient_stability_b}
    \end{subfigure}\hfill
    \begin{subfigure}[t]{0.325\linewidth}
        \centering
        \includegraphics[width=\linewidth]{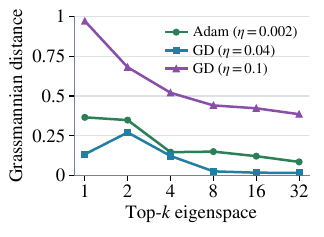}
        \caption{Gauss--Newton}
        \label{fig:hessian_gradient_stability_c}
    \end{subfigure}
    \caption{\textbf{Learning-rate-dependent rotation of curvature directions and eigenspaces.}
    (a) Mean one-step rotation angles of the top Hessian eigendirection and the gradient under full-batch GD at different learning rates.
    At small learning rates, the Hessian eigendirection is relatively stable; at larger learning rates, it rotates dramatically despite the increasingly antiparallel gradients.
    (b--c) Mean Grassmannian distances between consecutive top-$k$ eigenspaces of the Hessian and Gauss--Newton matrices, respectively.
    At $\eta=0.1$, substantial rotation persists even for the top-32 eigenspaces of both matrices.}
    \label{fig:hessian_gradient_stability}
\end{figure}

\noindent\textbf{Stable Hessian Eigdirections at Small Learning Rates.}
As shown in \mbox{\cref{fig:hessian_gradient_stability}(\subref{fig:hessian_gradient_rotation_lr})}, at learning rates $\eta\leq0.01$, the top Hessian eigendirection remains nearly unchanged between consecutive optimization steps, exhibiting smaller rotation angles than the gradient. This relative stability of curvature information motivates its use in stabilizing optimization updates.

\noindent\textbf{Both Gradient and Hessian Rotate Dramatically at Large Learning Rates.}
As the learning rate increases, the stability of Hessian eigendirections breaks down. At $\eta=0.04$ and $\eta=0.1$, the top Hessian eigendirection rotates by an average of $62.5^\circ$ and $79.2^\circ$ per step, respectively, while the gradient also exhibits dramatic changes in direction, with consecutive gradients approaching antiparallel directions.

\textbf{At large learning rates, even the curvature directions used to construct an optimization update can change dramatically within that very step.} This may help explain why exploiting second-order information to stabilize large-step LLM optimization is particularly challenging.

\subsection{Hessian Rotation Extends Beyond Individual Eigenvectors}
\label{sec:hessian_permutation_vs_rotation}

\noindent\textbf{Motivation.}
Dramatic rotation of individual Hessian eigenvectors does not necessarily imply that the underlying eigenspace changes substantially. For example, two eigenvectors may exchange their order as their eigenvalues cross, while their joint eigenspace remains unchanged. If this were the case, a sufficiently large leading eigenspace might still provide stable curvature information for optimization. We therefore investigate whether increasing $k$ recovers a stable top-$k$ eigenspace.

\noindent\textbf{Setting and Measurement.}
We adopt the LLM speedrun and full-batch GD settings from \cref{sec:llm_pretraining_hessian_rotation}. Let $U_t^{(k)}\in\mathbb{R}^{d\times k}$ contain the leading $k$ orthonormal eigenvectors of the Hessian at iteration $t$. We measure the normalized Grassmannian distance between consecutive eigenspaces,
\begin{equation}
    1-\frac{1}{k}\left\lVert (U_t^{(k)})^\top U_{t+1}^{(k)}\right\rVert_F^2,
\end{equation}
where a distance of zero indicates identical eigenspaces, and a distance of one indicates orthogonal eigenspaces. This metric is invariant to permutations and changes of orthonormal basis within each eigenspace. We consider $k\in\{1,2,4,8,16,32\}$ and perform the same measurements on the Gauss--Newton matrix.

\noindent\textbf{Increasing the Eigenspace Dimension Mitigates but Does Not Eliminate Rotation.}
As shown in \mbox{\cref{fig:hessian_gradient_stability}(\subref{fig:hessian_gradient_stability_b}--\subref{fig:hessian_gradient_stability_c})}, the Grassmannian distance generally decreases as $k$ increases. Nevertheless, rotation persists even for the top-32 eigenspaces across the tested settings. This phenomenon is particularly pronounced at \mbox{$\eta=0.1$}, where the Grassmannian distances remain approximately $0.5$ and $0.4$ for the Hessian and Gauss--Newton matrices, respectively. Thus, the observed rotation extends beyond individual eigenvectors to the leading eigenspaces themselves. Simply increasing the number of eigenvectors does not necessarily recover a stable curvature subspace for large-step optimization.

\section{Conclusion}

We began this work by asking whether the success of quadratic models in explaining deep learning optimization could translate into better optimization algorithms. Our findings reveal a gap between the explanatory and prescriptive power of quadratic models. Through a series of empirical investigations and algorithmic interventions, we identify four limitations of quadratic intuition in large-step LLM optimization. By studying separable logistic regression, we further uncover dramatic Hessian rotation as a mechanism underlying persistent supercritical sharpness, even in simple convex and deterministic settings. In LLM pretraining, we find that Hessian rotation becomes increasingly pronounced as the learning rate increases. These findings leave us considerably less optimistic about the prospects of developing second-order optimizers that outperform large-step first-order methods.

\textbf{Limitations.} Our analysis of logistic regression provides an understanding of Hessian rotation in a simplified setting. While we observe similarly dramatic Hessian rotation in LLM pretraining, we have yet to establish whether the same underlying mechanism governs these dynamics. More importantly, our current analysis does not quantitatively predict the evolution of the loss, gradient, or Hessian throughout LLM training.

\textbf{Future Directions.} We hope that this work motivates the development of mathematically tractable nonquadratic models that retain the simplicity of quadratic models while capturing the essential dynamics of large-step optimization. Ultimately, we seek theories that can quantitatively predict both optimization dynamics and the outcomes of algorithmic interventions, thereby providing reliable guidance for optimizer design.

\setlength{\bibsep}{0pt}
\bibliographystyle{plainnat}
\bibliography{ref}

\newpage
\appendix
\numberwithin{equation}{section}
\section{Convergence Rates and Tightness on Noisy Quadratic Models}
\label{app:merging_noisy_quadratics}

We prove Theorem~\ref{thm:merging_noisy_quadratic}
under the noisy quadratic model and learning rate schedules
defined in Section~\ref{sec:quadratic_failure_4_anytime_merging}.
Throughout the analysis, $H$, $\Sigma$, $\bm{\theta}_0$,
$\eta$, and $\rho$ are fixed as $T\to\infty$.

\subsection{Exact Second-Moment Dynamics}
\label{app:merging_second_moments}

Let $H\bm{v}_i=\lambda_i(H)\bm{v}_i$ be an orthonormal
eigendecomposition, and define the parameter error and noise
variance along each Hessian eigendirection:
\[
x_{i,t}=\bm{v}_i^\top(\bm{\theta}_t-\bm{\theta}^*),
\qquad
s_i=\bm{v}_i^\top\Sigma\bm{v}_i.
\]
Projecting the SGD update onto $\bm{v}_i$ gives
\[
x_{i,t+1}
=
(1-\eta_t\lambda_i(H))x_{i,t}
-\eta_t\bm{v}_i^\top\bm{\xi}_t.
\]
By independence and zero mean of the gradient noise,
\[
\mathbb{E}[x_{i,t+1}^2]
=
(1-\eta_t\lambda_i(H))^2\mathbb{E}[x_{i,t}^2]
+\eta_t^2s_i.
\]

For a learning rate schedule of length $N$, it is convenient
to index the learning rates backward from the end of training:
\[
b_{k,N}=\eta_{N-k},
\qquad
Q_{k,N}(\lambda)
=
\prod_{j=1}^{k}(1-\lambda b_{j,N})^2,
\qquad
Q_{0,N}(\lambda)=1.
\]
Unrolling the second-moment recursion yields
\begin{equation}
\label{eq:merging_exact_second_moment}
\mathbb{E}[x_{i,N}^2]
=
\underbrace{
x_{i,0}^2Q_{N,N}(\lambda_i(H))
}_{\text{Initialization error}}
+
\underbrace{
s_i\sum_{k=1}^{N}
b_{k,N}^2Q_{k-1,N}(\lambda_i(H))
}_{\text{Accumulated gradient noise}}.
\end{equation}
The expected excess loss is therefore
\begin{equation}
\label{eq:merging_last_iterate_loss}
\mathbb{E}[\mathcal{L}(\bm{\theta}_N)-\mathcal{L}^*]
=
\frac12\sum_{i=1}^{d}
\lambda_i(H)\mathbb{E}[x_{i,N}^2].
\end{equation}
In particular, only the noise variances along individual
Hessian eigendirections enter the expected loss;
simultaneous diagonalization of $H$ and $\Sigma$ is unnecessary.

Throughout the proof, we use the contraction inequality
\begin{equation}
\label{eq:merging_general_contraction}
(1-\lambda\eta f)^2 =1-\lambda\eta f(2-\lambda\eta f) \le e^{-\lambda\eta\delta f} \le e^{-\kappa f},
\end{equation}
valid for any eigenvalue $\lambda$ of $H$ and $f\in[0,1]$,
where
\[
\delta=2-\eta\lambda_{\max}(H)>0,
\qquad
\kappa=\eta\lambda_{\min}(H)\delta>0.
\]
We also denote the initial excess loss by
$\mathcal{R}_0=\mathcal{L}(\bm{\theta}_0)-\mathcal{L}^*$.

\subsection{Sharp Asymptotics for Learning Rate Decay}
\label{app:merging_asymptotics_proof}

\paragraph{A General Terminal Profile.}
\label{app:merging_terminal_profile}

The convergence rate of learning rate decay is determined
by how much gradient noise survives until the end of training.
As shown in \eqref{eq:merging_exact_second_moment},
each noise contribution is weighted by its squared learning
rate $b_{k,N}^2$ and the subsequent contraction $Q_{k-1,N}$.

Consider a decay profile
\[
b_{k,N}=\eta f(k/N),
\qquad
f(x)\sim cx^p
\quad(x\downarrow0),
\]
where $f:[0,1]\to[0,1]$ and $c,p>0$.
Assume that there exist positive constants $c_-,c_+$ such that
\[
c_-x^p\le f(x)\le c_+x^p,
\qquad x\in[0,1].
\]

Near the end of training, the cumulative learning rate satisfies
\[
\sum_{j=1}^{k}b_{j,N}
\sim
\frac{\eta c}{p+1}\frac{k^{p+1}}{N^p},
\qquad 1\ll k\ll N.
\]
Since the cumulative contraction is exponential in this quantity,
the gradient noise that survives until the final iterate
is concentrated in a terminal window of length
\begin{equation}
\label{eq:merging_effective_time_scale}
a_N=N^{p/(p+1)}.
\end{equation}
At $k\asymp a_N$, the learning rate is of order $a_N^{-1}$.
Thus, roughly $a_N$ noise contributions, with squared learning
rates of order $a_N^{-2}$, suggest an excess loss of order
$a_N^{-1}=N^{-p/(p+1)}$.

We now establish the exact asymptotics.
Fix a Hessian eigenvalue $\lambda$ and suppress its dependence
in $Q_{k,N}$. For any fixed $x>0$, take
$k=\lceil a_Nx\rceil$. Since $a_N^{p+1}=N^p$,
\[
a_Nb_{k,N}\to\eta cx^p,
\qquad
\sum_{j<k}b_{j,N}
\to\frac{\eta c}{p+1}x^{p+1}.
\]
The latter limit follows from
$\sum_{j<k}j^p\sim k^{p+1}/(p+1)$.
Moreover, $\max_{j<k}b_{j,N}=O(a_N^{-1})$, so
\[
\sum_{j<k}b_{j,N}^2
\le
\left(\max_{j<k}b_{j,N}\right)
\sum_{j<k}b_{j,N}
\to0.
\]
Expanding the logarithm of the cumulative contraction gives
\[
\log Q_{k-1,N} = 2\sum_{j<k}\log(1-\lambda b_{j,N}) = -2\lambda\sum_{j<k}b_{j,N} +O\left(\sum_{j<k}b_{j,N}^2\right) \longrightarrow -\frac{2\lambda\eta c}{p+1}x^{p+1}.
\]
Consequently,
\[
a_N^2b_{k,N}^2Q_{k-1,N}
\longrightarrow
(\eta c)^2x^{2p}
\exp\left(
-\frac{2\lambda\eta c}{p+1}x^{p+1}
\right).
\]

To convert this pointwise limit into a limit of the noise sum,
define the step function
\[
g_N(x)=a_N^2b_{k,N}^2Q_{k-1,N},
\qquad
x\in\left(\frac{k-1}{a_N},\frac{k}{a_N}\right],
\]
for $k=1,\ldots,N$, and set $g_N(x)=0$ elsewhere.
Then
\[
\int_0^\infty g_N(x)\,dx
=
a_N\sum_{k=1}^{N}b_{k,N}^2Q_{k-1,N}.
\]

By the bounds on $f$ and \eqref{eq:merging_general_contraction},
\[
a_Nb_{k,N} \le \eta c_+\left(\frac{k}{a_N}\right)^p,\qquad Q_{k-1,N} \le \exp\left( -\frac{\kappa c_-}{N^p} \sum_{j=1}^{k-1}j^p \right) \le \exp\left[ -\frac{\kappa c_-}{p+1} \left(\frac{k-1}{a_N}\right)^{p+1} \right].
\]
Hence, $g_N$ is dominated by the integrable function
\[
(\eta c_+)^2(x+1)^{2p}
\exp\left[
-\frac{\kappa c_-}{p+1}(x-1)_+^{p+1}
\right].
\]
The dominated convergence theorem therefore yields
\begin{equation}
\label{eq:merging_terminal_profile_limit}
\lim_{N\to\infty} a_N\sum_{k=1}^{N}b_{k,N}^2Q_{k-1,N} = (\eta c)^2 \int_0^\infty x^{2p} \exp\left( -\frac{2\lambda\eta c}{p+1}x^{p+1} \right)\,dx.
\end{equation}

Meanwhile, the initialization error is exponentially small:
\[
Q_{N,N}
\le
\exp\left(
-\kappa c_-\sum_{k=1}^{N}(k/N)^p
\right)
\le
\exp\left(-\frac{\kappa c_-N}{p+1}\right).
\]
Evaluating the integral in
\eqref{eq:merging_terminal_profile_limit} using
\[
\int_0^\infty x^{2p}e^{-ax^{p+1}}\,dx
=
\frac{1}{p+1}
\Gamma\left(\frac{2p+1}{p+1}\right)
a^{-(2p+1)/(p+1)},
\]
and substituting into
\eqref{eq:merging_exact_second_moment}
and \eqref{eq:merging_last_iterate_loss}, we obtain
\begin{equation}
\label{eq:merging_general_terminal_asymptotics}
\begin{aligned}
\mathbb{E}[\mathcal{L}(\bm{\theta}_N)-\mathcal{L}^*] &= \frac14 \Gamma\left(\frac{2p+1}{p+1}\right) \left(\frac{p+1}{2}\right)^{p/(p+1)} (\eta c)^{1/(p+1)}\\
&\quad\times \operatorname{Tr}\left(H^{-p/(p+1)}\Sigma\right) N^{-p/(p+1)} +o(N^{-p/(p+1)}).
\end{aligned}
\end{equation}
Thus, the terminal exponent $p$ determines the convergence
exponent $p/(p+1)$.

\paragraph{Linear and Cosine Decay.}
\label{app:merging_linear_cosine_constants}

The reversed learning rate profiles of linear and cosine decay are
\[
f_{\mathrm{lin}}(x)=x,
\qquad
f_{\mathrm{cos}}(x)
=
\sin^2\left(\frac{\pi x}{2}\right)
\sim\frac{\pi^2}{4}x^2.
\]
Both satisfy the assumptions above. Substituting
$(p,c)=(1,1)$ and $(2,\pi^2/4)$ into
\eqref{eq:merging_general_terminal_asymptotics} gives
\begin{equation}
\begin{aligned}
\mathcal{R}_{\mathrm{lin}}(T)
&=
\frac{\sqrt{\pi\eta}}8
\operatorname{Tr}(H^{-1/2}\Sigma)
T^{-1/2}
+o(T^{-1/2}),\\[4pt]
\mathcal{R}_{\mathrm{cos}}(T)
&=
\frac{\Gamma(5/3)(3\pi)^{2/3}}{2^{10/3}}
\eta^{1/3}
\operatorname{Tr}(H^{-2/3}\Sigma)
T^{-2/3}
+o(T^{-2/3}).
\end{aligned}
\end{equation}
Cosine decay achieves a faster asymptotic rate because
its learning rate vanishes quadratically, rather than
linearly, near the end of training.

\paragraph{Warmup-Stable-Decay.}
\label{app:merging_wsd_constant}

WSD consists of $n=T-m$ constant-learning-rate steps
followed by $m=\lceil\rho T\rceil$ linear-decay steps.
During the constant-learning-rate phase, the second-moment
recursion gives
\[
\mathbb{E}[x_{i,n}^2] = (1-\eta\lambda_i(H))^{2n}x_{i,0}^2 + \frac{\eta s_i} {\lambda_i(H)(2-\eta\lambda_i(H))} \left[1-(1-\eta\lambda_i(H))^{2n}\right].
\]
Summing over Hessian eigendirections and applying
\eqref{eq:merging_general_contraction} yields
\begin{equation}
\label{eq:merging_wsd_stable_bound}
\mathbb{E}[\mathcal{L}(\bm{\theta}_n)-\mathcal{L}^*]
\le
\mathcal{R}_0e^{-\kappa n}
+
\frac{\eta\operatorname{Tr}(\Sigma)}{2\delta}.
\end{equation}
The subsequent linear cooldown exponentially contracts
this uniformly bounded error. Consequently, only the
gradient noise introduced during the cooldown contributes
to the leading asymptotic term.

Applying the linear-decay result with horizon $m$,
and using $m/T\to\rho>0$, gives
\begin{equation}
\mathcal{R}_{\mathrm{wsd}}(T) = \frac{\sqrt{\pi\eta}}8 \operatorname{Tr}(H^{-1/2}\Sigma) m^{-1/2} +o(m^{-1/2}) = \frac{\sqrt{\pi\eta}}{8\sqrt{\rho}} \operatorname{Tr}(H^{-1/2}\Sigma) T^{-1/2} +o(T^{-1/2}).
\end{equation}

\subsection{Sharp Asymptotics for Model Merging}
\label{app:merging_uniform_constant}

Unlike learning rate decay, uniform model merging
can average gradient noise over the entire training trajectory.
To see why, summing the constant-learning-rate SGD updates
gives the telescoping identity
\begin{equation}
\label{eq:merging_telescoping}
H(\bar{\bm{\theta}}_T-\bm{\theta}^*)
=
\frac{\bm{\theta}_0-\bm{\theta}_T}{\eta T}
-
\frac1T\sum_{t=0}^{T-1}\bm{\xi}_t.
\end{equation}
Thus, up to an endpoint correction, model merging is
equivalent to averaging independent gradient noises
preconditioned by $H^{-1}$.

Let
\[
A=I-\eta H,
\qquad
q=\|A\|_2<1,
\qquad
\bm{e}_0=\bm{\theta}_0-\bm{\theta}^*.
\]
Unrolling the SGD recursion gives
\[
\bm{\theta}_T-\bm{\theta}^*
=
A^T\bm{e}_0
-\eta\sum_{s=0}^{T-1}A^{T-1-s}\bm{\xi}_s,
\]
where $A^T$ denotes the $T$-th matrix power.
Substituting into \eqref{eq:merging_telescoping} yields
\begin{equation}
\label{eq:merging_exact_average}
\bar{\bm{\theta}}_T-\bm{\theta}^* = \underbrace{ \frac1{\eta T}H^{-1}(I-A^T)\bm{e}_0 }_{\text{Initialization error}} - \underbrace{ \frac1T H^{-1} \sum_{s=0}^{T-1}(I-A^{T-1-s})\bm{\xi}_s }_{\text{Averaged gradient noise}}.
\end{equation}

By independence and zero mean of the gradient noise,
the expected excess loss is exactly
\begin{equation}
\label{eq:merging_exact_risk}
\mathcal{R}_{\mathrm{merge}}(T) = \frac{ \bm{e}_0^\top H^{-1}(I-A^T)^2\bm{e}_0 }{2\eta^2T^2} + \frac1{2T^2} \sum_{r=0}^{T-1} \operatorname{Tr}\left[ \Sigma H^{-1}(I-A^r)^2 \right].
\end{equation}
Expanding the matrix sum,
\begin{equation}
\label{eq:merging_geometric_expansion}
\sum_{r=0}^{T-1}(I-A^r)^2
=
TI
-2\sum_{r=0}^{T-1}A^r
+\sum_{r=0}^{T-1}A^{2r}.
\end{equation}
Since $q<1$, both geometric series remain uniformly bounded,
while the first term grows linearly with $T$.
Therefore,
\begin{equation}
\mathcal{R}_{\mathrm{merge}}(T)
=
\frac{\operatorname{Tr}(H^{-1}\Sigma)}{2T}
+O(T^{-2}).
\end{equation}
In particular, the leading constant is independent of $\eta$.

More precisely, using
\[
\sum_{r=0}^{T-1}A^r
=(I-A)^{-1}(I-A^T),
\]
and the analogous identity for $A^2$,
\eqref{eq:merging_exact_risk} further gives
\begin{equation}
\mathcal{R}_{\mathrm{merge}}(T) = \frac{\operatorname{Tr}(H^{-1}\Sigma)}{2T} + \frac1{2T^2} \left\{ \frac{\bm{e}_0^\top H^{-1}\bm{e}_0}{\eta^2} + \operatorname{Tr}\left[ \Sigma H^{-1} \left((I-A^2)^{-1}-2(I-A)^{-1}\right) \right] \right\} + O\left(\frac{q^T}{T^2}\right).
\end{equation}

\subsection{Explicit Finite-Time Bounds and Tightness}
\label{app:merging_finite_time}
\label{app:merging_finite_time_proof}

\paragraph{A General Noise Bound.}
\label{app:merging_contraction}

Fix a Hessian eigenvalue $\lambda$ and write
$b_k=b_{k,N}$ and $Q_k=Q_{k,N}(\lambda)$.
Since $0\le b_k\le\eta$,
\[
Q_{k-1}-Q_k
=
\lambda b_k(2-\lambda b_k)Q_{k-1}
\ge
\lambda\delta b_kQ_{k-1}.
\]
Setting $b_0=0$, multiplication by $b_k$ and
summation by parts give
\begin{equation}
\label{eq:merging_noise_bound}
\lambda\delta\sum_{k=1}^{N}b_k^2Q_{k-1} \le \sum_{k=1}^{N}b_k(Q_{k-1}-Q_k) = \sum_{k=0}^{N-1}(b_{k+1}-b_k)Q_k-b_NQ_N \le \sum_{k=0}^{N-1}(b_{k+1}-b_k)Q_k.
\end{equation}
Hence, the accumulated gradient noise can be bounded
through the increments of the reversed learning rate.

The initialization error admits a common bound for
linear and cosine decay. In both cases,
\[
\sum_{k=1}^{N}\frac{b_k}{\eta}=\frac{N+1}{2},
\]
so \eqref{eq:merging_general_contraction} gives
\begin{equation}
\label{eq:merging_decay_initialization_bound}
Q_N
\le
\exp\left(-\kappa\sum_{k=1}^{N}\frac{b_k}{\eta}\right)
=
e^{-\kappa(N+1)/2}.
\end{equation}

\paragraph{Linear Decay.}
\label{app:merging_linear_bound}

For linear decay,
\[
b_k=\frac{\eta k}{N},
\qquad
Q_k\le
\exp\left(-\frac{\kappa k^2}{2N}\right),
\]
where the latter follows from
\eqref{eq:merging_general_contraction}.
Substituting into \eqref{eq:merging_noise_bound},
\[
\sum_{k=1}^{N}b_k^2Q_{k-1} \le \frac{\eta}{\lambda\delta N} \sum_{k=0}^{N-1}Q_k \le \frac{\eta}{\lambda\delta N} \left[ 1+\int_0^\infty e^{-\kappa x^2/(2N)}\,dx \right] = \frac{\eta}{\lambda\delta N} \left(1+\sqrt{\frac{\pi N}{2\kappa}}\right).
\]
Combining this with
\eqref{eq:merging_decay_initialization_bound},
summing over Hessian eigendirections, and setting $N=T$,
we obtain
\begin{equation}
\label{eq:merging_linear_finite_time}
\mathcal{R}_{\mathrm{lin}}(T)
\le
\mathcal{R}_0e^{-\kappa(T+1)/2}
+
\frac{\eta\operatorname{Tr}(\Sigma)}{2\delta T}
\left(1+\sqrt{\frac{\pi T}{2\kappa}}\right).
\end{equation}

\paragraph{Cosine Decay.}
\label{app:merging_cosine_bound}

For cosine decay,
\[
b_k=\eta\sin^2\left(\frac{\pi k}{2N}\right).
\]
Using
\[
x^2
\le\sin^2\left(\frac{\pi x}{2}\right)
\le\frac{\pi^2x^2}{4},
\qquad x\in[0,1],
\]
together with \eqref{eq:merging_general_contraction},
we obtain
\[
Q_k\le
\exp\left(-\frac{\kappa k^3}{3N^2}\right).
\]
Moreover, integrating the derivative of the reversed cosine
profile and using $\sin(\pi x)\le\pi x$ gives
\[
b_{k+1}-b_k
\le
\frac{\eta\pi^2(2k+1)}{4N^2}.
\]
Hence, \eqref{eq:merging_noise_bound} yields
\[
\sum_{k=1}^{N}b_k^2Q_{k-1}
\le
\frac{\eta\pi^2}{4\lambda\delta N^2}
\sum_{k=0}^{\infty}
(2k+1)
\exp\left(-\frac{\kappa k^3}{3N^2}\right).
\]

For any $a>0$ and $k\ge1$, we have
$e^{-ak^3}\le e^{-ax^3}$ on $[k-1,k]$ and
$\int_{k-1}^{k}(2x+2)\,dx=2k+1$. Therefore,
\[
\sum_{k=0}^{\infty}(2k+1)e^{-ak^3} \le 1+\int_0^\infty(2x+2)e^{-ax^3}\,dx = 1+\frac{2\Gamma(2/3)}3a^{-2/3} +\frac{2\Gamma(1/3)}3a^{-1/3}.
\]
Taking $a=\kappa/(3N^2)$, combining with
\eqref{eq:merging_decay_initialization_bound},
and summing over Hessian eigendirections at $N=T$ gives
\begin{equation}
\label{eq:merging_cosine_finite_time}
\mathcal{R}_{\mathrm{cos}}(T) \le \mathcal{R}_0e^{-\kappa(T+1)/2} + \frac{\pi^2\eta\operatorname{Tr}(\Sigma)}{8\delta T^2} \left[ 1+ \frac{2\Gamma(2/3)}3 \left(\frac{3T^2}{\kappa}\right)^{2/3} + \frac{2\Gamma(1/3)}3 \left(\frac{3T^2}{\kappa}\right)^{1/3} \right].
\end{equation}

\paragraph{Warmup-Stable-Decay.}
\label{app:merging_wsd_bound}

Applying the linear-decay bound
\eqref{eq:merging_linear_finite_time}
over the $m$ cooldown steps, with inherited error bounded by
\eqref{eq:merging_wsd_stable_bound}, gives
\begin{equation}
\label{eq:merging_wsd_finite_time}
\mathcal{R}_{\mathrm{wsd}}(T) \le \left( \mathcal{R}_0e^{-\kappa n} + \frac{\eta\operatorname{Tr}(\Sigma)}{2\delta} \right)e^{-\kappa(m+1)/2} + \frac{\eta\operatorname{Tr}(\Sigma)}{2\delta m} \left(1+\sqrt{\frac{\pi m}{2\kappa}}\right).
\end{equation}

\paragraph{Uniform Model Merging.}
\label{app:merging_uniform_bound}

For every eigenvalue $a\in(-1,1)$ of $A$,
\[
(1-a^T)^2\le4,
\]
and
\[
\sum_{r=0}^{T-1}(1-a^r)^2 = T-2\frac{1-a^T}{1-a} +\frac{1-a^{2T}}{1-a^2} \le T+\frac1{1-q^2}.
\]
Since $A$ and $H$ share an orthonormal eigenbasis,
these inequalities imply
\[
H^{-1}(I-A^T)^2 \preceq4H^{-1},\qquad H^{-1}\sum_{r=0}^{T-1}(I-A^r)^2 \preceq \left(T+\frac1{1-q^2}\right)H^{-1}.
\]
Substituting into the exact expected loss
\eqref{eq:merging_exact_risk}
and using $\Sigma\succeq0$ yields
\begin{equation}
\label{eq:merging_uniform_finite_time}
\mathcal{R}_{\mathrm{merge}}(T)
\le
\frac{\operatorname{Tr}(H^{-1}\Sigma)}{2T}
+
\frac1{T^2}
\left[
\frac{2\bm{e}_0^\top H^{-1}\bm{e}_0}{\eta^2}
+
\frac{\operatorname{Tr}(H^{-1}\Sigma)}
{2(1-q^2)}
\right].
\end{equation}

\paragraph{Tightness.}
\label{app:merging_tightness}

Since $H\succ0$ and $\Sigma\succeq0$ is nonzero,
\[
\operatorname{Tr}(H^{-\alpha}\Sigma)
=
\operatorname{Tr}
\left(H^{-\alpha/2}\Sigma H^{-\alpha/2}\right)>0,
\qquad \alpha>0.
\]
All leading constants in the asymptotic equalities
are therefore strictly positive, establishing matching
upper and lower convergence rates for every fixed
admissible instance.
This completes the proof of
Theorem~\ref{thm:merging_noisy_quadratic}.

\section{Proof of Theorem~\ref{thm:persistent_supercritical_sharpness}: Arbitrarily Long Supercritical Sharpness and Hessian Rotation}
\label{app:supercritical_sharpness_proof}

The key observation is that the two feature vectors have a negative
inner product: an update along one feature increases its own margin
while decreasing the margin of the other. Thus, if one example
dominates the gradient, the GD update may turn the other example
into the new minimum-margin example.

Our goal is to construct a trajectory in which the two examples
exchange roles at every iteration. The main difficulty is that
this exchange requires a precise cancellation between a large
margin and a large GD update at every step.

Rather than searching directly for an initialization that produces
such a trajectory, we treat the entire trajectory as unknown and
impose the exact GD equations as constraints.
After an appropriate rescaling, these constraints reduce to a
simple linear system in the infinite-learning-rate limit.
We then use the implicit function theorem to lift the limiting
solution to an exact GD trajectory at finite learning rates.

\subsection{Margin Dynamics and Limiting Alternating Trajectory}
\label{app:supercritical_sharpness_exact_gd}
\label{app:supercritical_sharpness_construction}

\paragraph{Exact Margin Dynamics.}

The two feature vectors in
Theorem~\ref{thm:persistent_supercritical_sharpness}
satisfy
\[
    \|\bm{x}_1\|=\|\bm{x}_2\|=1,
    \qquad
    \bm{x}_1^\top\bm{x}_2=-\frac14.
\]
Let $c=1/4$, $\varepsilon=2/\eta$, and define
\[
    q(m)=\frac{1}{1+e^m},
    \qquad
    m_{i,t}=\bm{x}_i^\top\bm{\theta}_t.
\]
Gradient descent on the average logistic loss satisfies
\[
    \bm{\theta}_{t+1}
    =
    \bm{\theta}_t+
    \frac{\eta}{2}
    \sum_{i=1}^{2}q(m_{i,t})\bm{x}_i.
\]
Taking the inner product with $\bm{x}_i$ yields
\begin{equation}
    \label{eq:supercritical_margin_dynamics}
    m_{i,t+1}
    =
    m_{i,t}
    +
    \varepsilon^{-1}
    \left[q(m_{i,t})-cq(m_{j,t})\right],
    \qquad j\ne i.
\end{equation}
The negative interaction between the two examples is captured
by the term $-cq(m_{j,t})$: the gradient contribution of one
example decreases the margin of the other.

\paragraph{Designing an Alternating Trajectory.}

Fix a horizon $T\geq1$.
To obtain dramatic Hessian rotation at every iteration,
we seek a trajectory in which only one example contributes
substantially to the Hessian, and this example switches
after every update.

Specifically, we designate sample 1 as the \emph{active}
example at even iterations and sample 2 at odd iterations,
with the other example being \emph{inactive}.
As $\varepsilon\to0^+$, we seek the following separation
of margin scales:
\[
    \begin{cases}
        m_{\mathrm{active},t}=\Theta(1),\\
        m_{\mathrm{inactive},t}=\Theta(\varepsilon^{-1}),
    \end{cases}
    \qquad t=0,\ldots,T,
\]
with both margins positive.
The active example then retains a nonvanishing contribution
to the Hessian, whereas the inactive example's contribution
vanishes.

Why is such a trajectory difficult to construct?
At every iteration, the active example must acquire a
margin of order $\varepsilon^{-1}$, while the inactive
example must return from a margin of order
$\varepsilon^{-1}$ to a finite positive margin.
The latter requires a precise cancellation between the
current margin and the GD update.

Instead of controlling these cancellations by choosing
both initial margins in advance, we treat all $2(T+1)$
margins along the trajectory as unknown variables,
subject to the $2T$ equations in
\eqref{eq:supercritical_margin_dynamics}.
This reformulation preserves the two degrees of freedom
of the original initialization, but allows us to impose
boundary conditions at different iterations.

\paragraph{Rescaling the Margins.}

The desired trajectory contains margins of two different scales.
To obtain a finite limiting system, we rescale the inactive
margin by $\varepsilon$ while retaining the finite-scale
information of the active margin.

Specifically, we parameterize
\[
    m_{\mathrm{active},t}
    =
    \log\frac{1-p_t}{p_t},
    \qquad
    m_{\mathrm{inactive},t}
    =
    \frac{R_t}{\varepsilon},
\]
where $p_t\in(0,1/2)$ is the gradient weight of the active
example and $R_t>0$ is the rescaled inactive margin.

Under this parameterization, the desired separation of
margin scales follows immediately if
\[
    p_t\longrightarrow p_t^*\in(0,1/2),
    \qquad
    R_t\longrightarrow R_t^*>0
\]
as $\varepsilon\to0^+$.

Importantly, these limiting variables need only lie in
an open region, rather than satisfy additional equality
constraints. Thus, any sufficiently small perturbation
of a limiting solution within this region preserves the
desired margin scales.

\begin{samepage}
Since the two examples exchange roles after every update,
the active margin at iteration $t$ becomes the inactive
margin at iteration $t+1$, and vice versa.
Substituting the parameterization into
\eqref{eq:supercritical_margin_dynamics}
and multiplying both sides by $\varepsilon$ gives
\begin{equation}
    \label{eq:supercritical_alternating_system}
    R_{t+1} = \varepsilon\log\frac{1-p_t}{p_t} +p_t-cq(R_t/\varepsilon), \qquad
    \varepsilon\log\frac{1-p_{t+1}}{p_{t+1}} = R_t+q(R_t/\varepsilon)-cp_t,
\end{equation}
for $t=0,\ldots,T-1$.
\par
\end{samepage}

For every $\varepsilon>0$, these $2T$ equations are
equivalent to the exact GD margin dynamics under our
parameterization.

\paragraph{Solving the Limiting System.}

As $\varepsilon\to0^+$, the inactive example's gradient
weight $q(R_t/\varepsilon)$ vanishes exponentially
for every fixed $R_t>0$.
Consequently, the nonlinear system
\eqref{eq:supercritical_alternating_system}
reduces to the linear system
\begin{equation}
    \label{eq:supercritical_limiting_system}
    R_{t+1}=p_t,
    \qquad
    R_t=cp_t,
    \qquad t=0,\ldots,T-1.
\end{equation}

The two equalities have natural interpretations.
The first describes how the active example acquires
a large margin after the update.
The second captures the essential cancellation:
the gradient contribution of the active example
cancels the leading-order margin of the inactive
example, allowing the latter to become active at
the next iteration.

Combining the two equalities at consecutive iterations
gives
\[
    p_{t+1}=\frac{p_t}{c},
    \qquad t=0,\ldots,T-2,
\]
and hence
\[
    p_t=c^{-t}p_0,
    \qquad t=0,\ldots,T-1.
\]

Thus, sustaining the alternating trajectory requires
the gradient weight of the active example to grow
geometrically.
To sustain this behavior for $T$ updates while keeping
all intermediate active margins positive, we choose
\[
    p_0=c^T.
\]
This gives $p_t=c^{T-t}\leq c<1/2$ for every $t<T$.

\paragraph{Choosing the Terminal Loss.}

The geometric growth of $p_t$ raises a natural question:
how can the constructed trajectory achieve a reduction
in the loss?

The key observation is that the terminal probability
$p_T$ does not appear in the limiting system
\eqref{eq:supercritical_limiting_system}.
Its value determines the finite remainder of the last
margin cancellation, but not the leading-order dynamics.

Once $p_0$ is fixed, the limiting system uniquely
determines $R_0,\ldots,R_T$ and $p_1,\ldots,p_{T-1}$.
In particular, the initial inactive margin is constrained
by $R_0=cp_0$.
In contrast, $p_T$ remains free in the limiting system.

We can therefore use $p_0$ and $p_T$ as our two boundary
conditions, rather than specifying both initial margins.

Under our margin parameterization, the loss is
\begin{equation}
    \label{eq:supercritical_loss_in_margins}
    \mathcal{L}(\bm{\theta}_t)
    =
    \frac12\left[
        -\log(1-p_t)
        +
        \log(1+e^{-R_t/\varepsilon})
    \right].
\end{equation}
As $\varepsilon\to0^+$, the second term vanishes,
and the loss is determined entirely by the active
example's gradient weight.

Although $p_t$ grows geometrically for $t<T$,
we can independently choose a smaller terminal
value to achieve substantial endpoint loss reduction.
Specifically, we set
\[
    p_T=cp_0=c^{T+1}.
\]

With these two boundary conditions, the limiting
system admits the explicit solution
\begin{equation}
    \label{eq:supercritical_limiting_solution}
    p_t^*=c^{T-t}, \qquad t=0,\ldots,T-1, \qquad p_T^*=c^{T+1}, \qquad R_t^*=c^{T+1-t}, \qquad
    t=0,\ldots,T.
\end{equation}

All limiting probabilities lie strictly in $(0,1/2)$,
and all rescaled inactive margins are strictly positive.
The limiting solution therefore has exactly the
desired separation of margin scales.

It remains to establish that this limiting solution
can be realized by an exact GD trajectory at a
sufficiently large but finite learning rate.

\subsection{Existence of an Exact GD Trajectory}
\label{app:supercritical_sharpness_existence}

We now fix the two boundary conditions
\[
    p_0=p_0^*,
    \qquad
    p_T=p_T^*.
\]
The system \eqref{eq:supercritical_alternating_system}
then contains $2T$ equations in the $2T$ unknowns
\[
    R_0,\ldots,R_T,
    \qquad
    p_1,\ldots,p_{T-1}.
\]

At $\varepsilon=0$, we have already constructed a
solution to this system.
We now regard $\varepsilon$ as a perturbation parameter
and apply the implicit function theorem:
if the system is continuously differentiable and its
Jacobian with respect to the unknowns is nonsingular
at the limiting solution, then a small change in
$\varepsilon$ can be compensated by a small change
in the trajectory.

We verify these two conditions below.

\paragraph{Smoothness at $\varepsilon=0$.}

The only potentially singular term in
\eqref{eq:supercritical_alternating_system} is
\[
    q(R/\varepsilon)
    =
    \frac{e^{-R/\varepsilon}}
         {1+e^{-R/\varepsilon}}.
\]
For $R>0$, this term admits a smooth extension
across $\varepsilon=0$ by defining it to be zero
for $\varepsilon\leq0$.
Indeed, $e^{-R/\varepsilon}$ and all its derivatives
vanish as $\varepsilon\to0^+$, locally uniformly
for $R>0$.

Since $R_t^*>0$ and $p_t^*\in(0,1/2)$ for every $t$,
all terms in
\eqref{eq:supercritical_alternating_system}
are continuously differentiable in a neighborhood
of the limiting solution.

\paragraph{Nonsingularity of the Jacobian.}

It suffices to show that the Jacobian has a trivial
kernel. In other words, there is no nonzero infinitesimal
perturbation of the limiting trajectory that preserves
all equations and both boundary conditions to first order.

Since the limiting system
\eqref{eq:supercritical_limiting_system}
is linear, any perturbation in the kernel satisfies
\[
    \delta R_{t+1}=\delta p_t,
    \qquad
    \delta R_t=c\,\delta p_t,
    \qquad t=0,\ldots,T-1,
\]
together with
\[
    \delta p_0=\delta p_T=0.
\]

Combining the two equalities at consecutive iterations
gives
\[
    \delta p_{t+1}
    =
    \frac{\delta p_t}{c},
    \qquad t=0,\ldots,T-2.
\]
Since $\delta p_0=0$, all $\delta p_t$ vanish.
Substituting back then gives $\delta R_t=0$ for every $t$.

The Jacobian is therefore a square matrix with a
trivial kernel, and hence is nonsingular.

\paragraph{Applying the Implicit Function Theorem.}

Both conditions of the implicit function theorem
are now satisfied at the limiting solution
\eqref{eq:supercritical_limiting_solution}.
Consequently, for every sufficiently small
$\varepsilon>0$, there exists a solution of the
exact system \eqref{eq:supercritical_alternating_system}
such that
\begin{equation}
    \label{eq:supercritical_solution_convergence}
    p_t(\varepsilon)\longrightarrow p_t^*,
    \qquad
    R_t(\varepsilon)\longrightarrow R_t^*,
    \qquad t=0,\ldots,T.
\end{equation}

Since the limiting solution lies strictly inside
the region $p_t\in(0,1/2)$ and $R_t>0$,
the exact solutions remain in this region for
sufficiently small $\varepsilon>0$.

Returning to the original margins, we obtain
\[
    m_{\mathrm{active},t}
    \longrightarrow
    \log\frac{1-p_t^*}{p_t^*}>0,
\]
whereas
\[
    m_{\mathrm{inactive},t}
    =
    \frac{R_t(\varepsilon)}{\varepsilon}
    =
    \Theta(\varepsilon^{-1})
    \longrightarrow+\infty.
\]
Thus, the desired separation of margin scales
is preserved, and the designated active example
is indeed the unique minimum-margin example
at every iteration.

Finally, since $\bm{x}_1$ and $\bm{x}_2$ are linearly
independent, the two initial margins uniquely determine
an initialization $\bm{\theta}_0$.
The constructed margin sequence satisfies the exact
GD equations, so gradient descent from this
initialization follows the constructed trajectory exactly.

We have therefore established the existence of an
alternating GD trajectory for every sufficiently
large finite learning rate.

\subsection{Proof of the Three Claims}
\label{app:supercritical_sharpness_claims}

We now consider the family of exact GD trajectories
constructed above, with $T$ fixed and
$\eta=2/\varepsilon\to\infty$.
Let $i_t$ denote the active example at iteration $t$.

\paragraph{(i) Persistent Supercritical Sharpness and Loss Reduction.}

The Hessian of the average logistic loss is
\begin{equation}
    \label{eq:supercritical_exact_hessian}
    H_t
    =
    \frac12\sum_{i=1}^{2}
    q(m_{i,t})[1-q(m_{i,t})]
    \bm{x}_i\bm{x}_i^\top.
\end{equation}

Along the constructed trajectory, the inactive
example's gradient weight vanishes, while that
of the active example converges to $p_t^*>0$.
Thus,
\begin{equation}
    \label{eq:supercritical_limiting_hessian}
    H_t
    \longrightarrow
    \frac12p_t^*(1-p_t^*)
    \bm{x}_{i_t}\bm{x}_{i_t}^\top.
\end{equation}

Since $\|\bm{x}_{i_t}\|=1$, we obtain
\[
    \lambda_{\max}(H_t)
    \longrightarrow
    \frac12p_t^*(1-p_t^*)>0.
\]
As $T$ is fixed, this implies
\[
    \min_{0\leq t\leq T}
    \eta\lambda_{\max}(H_t)
    \longrightarrow+\infty.
\]
Hence, for any prescribed $K>2$,
\[
    \eta\lambda_{\max}(H_t)>K,
    \qquad t=0,\ldots,T,
\]
simultaneously for all sufficiently large $\eta$.

For the endpoint loss,
\eqref{eq:supercritical_loss_in_margins} gives
\[
    \mathcal{L}(\bm{\theta}_t)
    \longrightarrow
    -\frac12\log(1-p_t^*).
\]
By strict convexity of $-\log(1-p)$ and its
value zero at $p=0$,
\[
    -\log(1-cp)
    <
    c[-\log(1-p)],
    \qquad p,c\in(0,1).
\]
Since $p_T^*=cp_0^*$ and $p_0^*=c^T$,
\[
    \lim_{\eta\to\infty}
    \frac{\mathcal{L}(\bm{\theta}_T)}
         {\mathcal{L}(\bm{\theta}_0)}
    =
    \frac{-\log(1-c^{T+1})}
         {-\log(1-c^T)}
    <
    c=\frac14.
\]
Consequently,
\[
    \mathcal{L}(\bm{\theta}_T)
    <
    \frac12\mathcal{L}(\bm{\theta}_0)
\]
for all sufficiently large $\eta$.

\paragraph{(ii) Cross-River Oscillations.}

Writing $\bm{\theta}_t=(w_t,\bar w_t)$, we have
\[
    m_{1,t}-m_{2,t}
    =
    2\sqrt{\frac58}\,\bar w_t.
\]
Since the unique minimum-margin example alternates
at every iteration, the sign of $m_{1,t}-m_{2,t}$
also alternates.
Therefore,
\[
    \bar w_t\bar w_{t+1}<0,
    \qquad t=0,\ldots,T-1.
\]
Thus, GD crosses the river $\bar w=0$ at every update.

\Needspace{6\baselineskip}
\paragraph{(iii) Large Hessian Eigenvector Rotation.}

By \eqref{eq:supercritical_limiting_hessian},
the limiting Hessian is a rank-one matrix with
a simple positive largest eigenvalue.
By continuity of the corresponding spectral
projector, the unit top eigenvector $\bm{v}_t$
satisfies
\[
    \bm{v}_t\bm{v}_t^\top
    \longrightarrow
    \bm{x}_{i_t}\bm{x}_{i_t}^\top.
\]

Since the active example alternates between samples
1 and 2,
\[
    |\bm{v}_t^\top\bm{v}_{t+1}|^2 = \operatorname{Tr}\left( \bm{v}_t\bm{v}_t^\top
    \bm{v}_{t+1}\bm{v}_{t+1}^\top \right) \longrightarrow |\bm{x}_1^\top\bm{x}_2|^2.
\]
Consequently,
\begin{equation}
    \label{eq:supercritical_limiting_rotation}
    \lim_{\eta\to\infty} \arccos\left( |\bm{v}_t^\top\bm{v}_{t+1}| \right) = \arccos\left(
    |\bm{x}_1^\top\bm{x}_2| \right) = \arccos\frac14 \approx75.52^\circ.
\end{equation}
Since $T$ is finite and $\arccos(1/4)>75^\circ$,
\[
    \min_{0\leq t<T}
    \arccos\left(
        |\bm{v}_t^\top\bm{v}_{t+1}|
    \right)>75^\circ
\]
for all sufficiently large $\eta$.

Taking a common sufficiently large threshold
$\eta_0(T,K)$ ensures that all three claims hold
simultaneously for every $\eta\geq\eta_0(T,K)$,
with the corresponding initialization determined
by the constructed trajectory.
\qed

\clearpage
\section{Experimental Settings}
\label{app:experimental_settings}

\noindent\textbf{Experimental Resources.}
All LLM experiments in this work are based on the publicly
available pretraining setup of \citet{wen2026fantastic}
in the Marin Speedrun project%
\footnote{\url{https://marin.community/speedrun/}},
including its pretraining datasets, model architectures,
and training recipes, with modifications described in
the corresponding sections.
No proprietary datasets, model checkpoints, architectures,
or training recipes are used in this work.

\noindent\textbf{Experimental Configurations.}
\Cref{tab:experimental_settings} summarizes the four
experimental settings used throughout this work.
The 27M Llama model has 12 layers, a hidden size of 384,
a feedforward dimension of 1,536, and six attention heads.
Throughout the main text, Adam refers to AdamW.

\begin{table}[htbp]
    \centering
    \caption{\textbf{LLM experimental configurations.}
    Model sizes exclude token embeddings and output projections. Tokens per
    parameter (TPP) are calculated using the exact parameter counts. For the
    speedrun settings, the token budgets correspond to the reference training
    runs.}
    \label{tab:experimental_settings}
    \small
    \setlength{\tabcolsep}{4pt}
    \renewcommand{\arraystretch}{1.14}
    \newcommand{\configcell}[1]{
        \begin{tabular}[c]{@{}c@{}}#1\end{tabular}
    }
    \begin{tabular*}{\linewidth}{@{\extracolsep{\fill}}lcccc@{}}
        \toprule
        Configuration
        & Small-data
        & \configcell{Larger-data /\\low-loss}
        & \configcell{130M\\speedrun}
        & \configcell{520M\\speedrun} \\
        \midrule
        Model size
            & 130M & 27M & 130M & 520M \\
        Architecture
            & Llama-130M & Llama (reduced)
            & Llama-130M & Llama-520M \\
        Fixed dataset size
            & 1,024 sequences & 4 TPP & --- & --- \\
        Reference token budget
            & --- & --- & 52.4B & 94.4B \\
        Sequence length
            & 4,096 & 4,096 & 4,096 & 4,096 \\
        Batch size (sequences)
            & \configcell{1,024\\(Full-batch)}
            & \configcell{27,648\\(Full-batch)}
            & 256 & 256 \\
        \midrule
        Optimizer
            & GD
            & \configcell{GD or\\AdamW $\to$ GD}
            & AdamW & AdamW \\
        Learning rate
            & \configcell{$0.004,\ 0.01,\ 0.04,$\\$0.4,\ 0.8$}
            & \configcell{AdamW: $0.002$\\
              GD: $0.01,\ 0.04,\ 0.1,\ 0.4$}
            & $0.002$ & $0.002$ \\
        AdamW $(\beta_1,\beta_2)$
            & --- & $(0.9,0.95)$ & $(0.9,0.95)$ & $(0.9,0.95)$ \\
        Weight decay
            & $0$ & \configcell{$0.2$ (AdamW)\\$0$ (GD)}
            & $0.2$ & $0.2$ \\
        LR schedule
            & Constant
            & \configcell{WSD (AdamW)\\Constant (GD)}
            & WSD & WSD \\
        Warmup steps
            & 0 & \configcell{1,000 (AdamW)\\0 (GD)}
            & 1,000 & 1,000 \\
        \bottomrule
    \end{tabular*}
\end{table}
\FloatBarrier

\noindent\textbf{Hessian Measurements.}
We estimate the leading Hessian eigenvalues and eigenvectors
using Lanczos iterations with Hessian--vector products.
For the Hessian rotation experiments, we track the four
leading eigenvectors across consecutive optimization steps.

\end{document}